%% file: main.tex
\documentclass[11pt,a4paper,twocolumn]{article}

\usepackage[
    margin=1in,
    columnsep=0.25in
]{geometry}

\usepackage{fontspec}
\usepackage{microtype}

\usepackage{amsmath,amssymb}

\usepackage{graphicx}
\usepackage{booktabs,array,tabularx,multirow}
\usepackage{caption}
\usepackage{subcaption}
\usepackage{placeins}
\usepackage{float}
\usepackage{algorithm}
\usepackage{algpseudocode}
\usepackage{tikz}
\usetikzlibrary{arrows.meta}

\usepackage{enumitem}
\usepackage{xcolor}
\usepackage[numbers,sort&compress]{natbib}
\usepackage[hidelinks]{hyperref}

\newcolumntype{Y}{>{\centering\arraybackslash}X}

\title{CSDD: Class-wise Shapley Contribution Dispersion
for Free-Rider Defense in Federated Classification}

\author{%
    Xiaodong Guo\textsuperscript{1} \quad
    Ruiyun Zheng\textsuperscript{2} \quad
    Yinan Sun\textsuperscript{3} \\[3pt]
    Zihan Zhang\textsuperscript{1} \quad
    Yanwen Mao\textsuperscript{1,*} \\[6pt]
    {\normalsize \textsuperscript{1}University of Nottingham Ningbo China, Ningbo, China} \\
    {\small\texttt{\{scxxg2, scyzz24, yanwen.mao\}@nottingham.edu.cn}} \\[4pt]
    {\normalsize \textsuperscript{2}State Grid Ningbo Power Supply Company} \\
    {\small\texttt{zhn\_ruiyun@163.com}} \\[4pt]
    {\normalsize \textsuperscript{3}University of Nottingham, Nottingham, United Kingdom} \\
    {\small\texttt{scyys25@nottingham.ac.uk}} \\[4pt]
    {\small \textsuperscript{*}Corresponding author} \\[2pt]
}
\date{}

\usepackage{xurl}
\makeatletter
\renewcommand{\maketitle}{%
    \twocolumn[{%
        \centering
        {\LARGE\@title\par}
        \vspace{10pt}
        {\large
            \begin{tabular}[t]{c}
                \@author
            \end{tabular}
            \par
        }
        \vspace{16pt}
    }]%
}
\makeatother
\begin{document}

\maketitle

\begin{abstract}

Federated learning relies on its contribution evaluation mechanism to incentivize participants to contribute local data for model training. However, it is subject to free-rider attacks in which malicious clients bypass this mechanism to obtain rewards while submitting uninformative or fabricated model updates. Existing approaches based on mathematical heuristics exhibit a critical limitation: carefully forged updates can mimic legitimate update statistics, training traces, or parameter similarities, making free riders difficult to identify. Meanwhile, neural-network-based approaches require a trustworthy bootstrapping process to train the detector and become less reliable as the proportion of attackers increases. To overcome these limitations, we propose CSDD, a knowledge-structure-aware contribution evaluation method that characterizes each client’s contribution as the expansion or stabilization of class-specific knowledge rather than aggregate loss reduction. In detail, each client’s marginal effect on every class is quantified using Shapley values, yielding a fine-grained contribution vector. Accordingly, free-riders exhibit near-zero positive contributions across classes, whereas honest clients contribute positively to at least some classes. Extensive experiments demonstrate the effectiveness of CSDD, including its ability to distinguish advanced free-rider attackers from honest clients and reliably evaluate client contributions under heterogeneous data distributions.

The source code for CSDD is available at \url{https://github.com/cyanpromise521/CSDD}.
\end{abstract}


\section{Introduction}
\label{sec:introduction}


Federated learning (FL) enables multiple clients to collaboratively train a shared model without exposing their private data~\cite{mcmahan2017fedavg}, making it attractive for privacy-sensitive applications such as
financial risk control~\cite{wang2024credit},
healthcare~\cite{dayan2021clinical},
energy systems~\cite{fekri2022load},
and intelligent transportation~\cite{liu2020traffic}. However, its collaborative nature also creates opportunities for free-rider attacks, in which participants obtain the global model or training rewards while avoiding the data and computational costs of genuine local training~\cite{lin2019freeriders}. Such behavior undermines contribution fairness, slows model convergence, increases the burden on honest clients, and ultimately threatens the sustainability of FL systems~\cite{fraboni2021freerider}. Existing defenses against free-riders in an FL system primarily detect free riders from statistical characteristics of model updates, parameter similarity, or evidence derived from local training trajectories. These methods assess the usefulness of client updates through indirect behavioral and statistical proxies and can therefore be bypassed by adversaries that submit carefully constructed updates resembling legitimate ones, as we will shown in Section~\ref{sec:tffr_attack}. In contrast, to the best of our knowledge, free-riders have no straightforward way to evade Shapley-value-based evaluation without making a genuine marginal contribution. Although Shapley-value-based methods offer a principled way to quantify marginal contributions~\cite{shapley1953value,liu2022gtg}, conventional formulations generally define utility through aggregate loss reduction. As stated in~\cite{jin2026svrfl}, updates from free-riders may consistantly receive inflated contribution scores by stabilizing aggregation or moving honest updates closer to the global model, despite introducing no substantive knowledge. To address these limitations, we propose a knowledge-structure-driven framework for contribution evaluation and free-rider detection in federated learning. Our central premise is that the essence of a client’s contribution lies not merely in reducing global loss, but in extending or stabilizing the model’s capabilities across independently measurable knowledge units. For classification tasks, we treat each class as a distinct knowledge unit and represent model capability as a multidimensional vector of class-wise performance. We then calculate Shapley values for individual classes to produce a fine-grained, interpretable contribution vector for each client. Experiments show that genuine local updates are shaped by clients’ private class distributions and therefore tend to exhibit differentiated marginal effects across classes. In contrast, free-rider updates derived primarily from random perturbations or global-model history tend to produce flatter class-wise contribution profiles. Based on this observation, we quantify contribution differentiation using the cross-class variance of each client’s Shapley vector and aggregate it across communication rounds to obtain a fixed-direction ranking score. This formulation enables the server to identify likely free riders by evaluating the structure of their task-specific contributions rather than relying solely on update similarity or aggregate loss reduction.

\section{Related Work}
\label{sec:related-work}


\subsection{Free-Rider Attacks}
\label{subsec:rw-attacks}

Free-rider attacks was first proposed by Lin et al. in 2019~\cite{lin2019freeriders}. In these attacks, spoofed clients attempt to obtain the global model or participation rewards without performing the local training required by the protocol, instead submitting fabricated updates. Such behavior compromises participation fairness, weakens incentives for honest collaboration, slows model convergence, and shifts a disproportionate training burden onto honest clients.

Free-rider attacks have several variants, among which disguised free-rider (DFR), scaled-delta free-rider (SDFR), and advanced free-rider (AFR) attacks are most well-recongnized. Fraboni et al. proposed DFR, in which a malicious client adds Gaussian perturbations to the received global model, with a time-dependent perturbation scale that decays over the course of training to mimic the stochastic behavior of genuine local updates~\cite{fraboni2021freerider}. Zhu et al. proposed SDFR and AFR. SDFR exploits the global optimization trajectory by rescaling the latest difference between consecutive global models according to the ratio of successive difference norms. Building on SDFR, AFR adds calibrated Gaussian noise to selected coordinates of the scaled update to more closely reproduce the deviations induced by genuine local training~\cite{zhu2021advanced}.

According to Wang et al.~\cite{wang2022selfish}, free-riders can be classified into two categories: anonymous free-riders and selfish free-riders.The former lack the local data or computational resources required to perform genuine training. More importantly, the latter possess private data but substitute public data for collaborative training, primarily because of privacy concerns or a desire to reduce computational costs. Such privacy concerns are supported by evidence that shared gradients can reveal private training data~\cite{zhu2019leakage}. Because selfish free-riders can use their private data to learn the statistical signatures of genuine local training and subsequently fabricate updates that reproduce these signatures, they create substantial opportunities to circumvent defenses based on update statistics.

Detecting free-riders is fundamentally challenging because the server can observe only the uploaded updates and cannot directly verify the local computations that produced them. Moreover, carefully crafted free-rider updates may preserve the performance of the global model, making accuracy an unreliable indicator of genuine participation~\cite{fraboni2021freerider}. Sophisticated camouflage strategies can further minimize the statistical and geometric discrepancies between fabricated and honest updates, while data heterogeneity may cause legitimate client updates to differ substantially~\cite{zhu2021advanced}. Consequently, the effectiveness of free-rider detection depends heavily on the attack strategy, the distribution of client data, and the information available to the defender~\cite{lin2019freeriders}.

%
%
%
%
%
%

\subsection{Free-Rider Detection: Approaches and Limitations}
\label{subsec:rw-defenses}

From the perspective of how core discriminative criteria are formulated, this paper classifies existing free-rider detection methods into two categories. The first relies on mathematical heuristics and indicators, whereas the second relies on neural networks.

\paragraph{Indicator-based detection}
Methods in this category derive explicit indicators from client updates, training-process information, or historical behavior using predefined statistics, similarity measures, or contribution functions. These indicators are then converted into suspicion scores or detection decisions through thresholding, clustering, or reputation mechanisms, without employing a dedicated neural detector.
Xu and Lyu proposed Robust and Fair Federated Learning (RFFL), which estimates client contributions through the cosine similarity between local gradients and a reputation-weighted aggregate gradient. Client reputations are smoothed across rounds and used to exclude low-reputation participants and allocate sparsified aggregate gradients, thereby linking model rewards to estimated contributions without requiring an auxiliary validation set~\cite{xu2021rffl}. Similarly, MDIFL uses gradient cosine similarity with two thresholds to classify clients as malicious, suspicious, or high-quality~\cite{wu2023mdifl}. MDIFL combines round-level decisions with reputation-based client selection and contract-based incentives, although its performance depends on the selected thresholds. Following the same line of research, DRFL also adopts similarity-based reputation evaluation, using a server-side reference gradient together with dual encryption~\cite{yuan2026drfl}.
Other methods exploit statistics collected during local training. WEF-Defense~\cite{chen2024wef} records how frequently penultimate-layer weights change beyond a dynamic threshold and compares the resulting client-reported frequency matrices using Euclidean distance, cosine similarity, and mean frequency. Another example is Nakamura’s S2-WEF which extends~\cite{chen2024wef} by combining inter-client WEF deviations with comparisons against server-simulated attack patterns, followed by clustering-based detection~\cite{nakamura2026dynamic}.

The common weakness of indicator-based methods is that their decision rules operate on indirect and potentially reproducible proxies for genuine contribution. Gradient directions, update statistics, and reported training trajectories may be correlated with honest local training, but they do not establish that an update was produced using the prescribed private data or that it contributes useful knowledge. A strategic free-rider can therefore submit a fabricated model
that mimics legitimate updates~\cite{zhu2021advanced}.
As we demonstrate in Section~\ref{sec:tffr_attack},
an attacker can use genuine local training to produce plausible
indicators while withholding the resulting update and submitting
a fabricated one instead.

This vulnerability has been demonstrated against similarity-based defenses: to target RFFL, Wang et al. replace the attacker's initial random upload with parameters obtained through public-data training~\cite{wang2022selfish}, thereby avoiding an initially low reputation, and subsequently construct updates using Adam. Similarly, WEF-Defense accumulates frequency matrices across rounds, a client's earlier honest behavior may continue to influence its record after it switches to free-riding, based on which Nakamura constructs counterfeit WEF matrices from intermediate weights generated using global-model differences and noise~\cite{nakamura2026dynamic}. However, these attacks each target one specific defense, and there remains a lack of systematic understanding of the weakness of the defense or a way to systematically exploit these defenses.

\paragraph{Neural network-based detection.}
Methods in this category employ neural networks to learn representations, reconstruction patterns, or scoring functions from client updates. These methods identify suspicious clients through classification, reconstruction errors, or estimated probability densities.
Lin et al. proposed STD-DAGMM~\cite{lin2019freeriders}, an extension of the Deep Autoencoding Gaussian Mixture Model (DAGMM) introduced by Zong et al.~\cite{zong2018dagmm}. STD-DAGMM combines autoencoder embeddings and reconstruction distances with the standard deviation of model updates. A neural estimation network then fits a Gaussian mixture model and assigns an energy score to each update, with high-energy updates regarded as suspicious. Based on the vanilla version of DAGMM, Delta-DAGMM, which applies a linear transformation to output-layer increments relative to the current global model has been introduced in~\cite{huang2022delta}. 
Neural detectors have also been incorporated into hybrid defense frameworks. FRAD combines DAGMM-based detection with historical contribution estimates and PageRank-based reputation scores~\cite{wang2024frad}, while ZeTFRi integrates a zero-trust mechanism for addressing external threats with a DAGMM-based component for detecting free-riders within the federation~\cite{edirimannage2025zetfri}.

A common weakness of these approaches is their reliance on client-submitted observations to learn the distribution of legitimate behavior, often without access to a trusted, contamination-free training set. Consequently, forged updates included during detector fitting can influence both representation learning and density estimation. Under uniform sample weighting, the influence of such updates increases with the proportion of free-riders, allowing the detector to reconstruct them more accurately or assign them higher likelihood. This contamination narrows the score separation between honest and forged updates and therefore degrades detection performance, particularly when free-riders constitute a substantial fraction of participating clients.
Empirical results reported in prior work are consistent with this limitation. Lin et al. observe a decline in AUC as the free-rider ratio increases, while Huang et al. report lower precision as the number of attackers grows~\cite{huang2022delta}. These findings indicate that neural-network-based detectors can be sensitive to attacker prevalence, especially when their learned representations and decision boundaries are fitted using potentially contaminated client updates.

\vspace{1em}
In summary, the two branches differ in how they characterize legitimate participation. Indicator-based methods specify legitimacy through predefined statistics, similarities, or training-process records, which strategic attackers may imitate or fabricate. Neural-network-based methods instead learn legitimacy patterns from received client observations, making them vulnerable to contamination when forged updates are included in detector fitting. Despite this methodological difference, both branches primarily determine whether a client’s behavior appears legitimate by comparing to other clients, rather than directly measuring whether its update contributes to the global model. This distinction leaves room for carefully constructed free-rider updates that satisfy the expected statistical or behavioral patterns without providing the intended private-data contribution.

This limitation motivates our contribution-based evaluation, which assesses an update according to its marginal effect on model utility rather than its resemblance to honest updates. To the best of our knowledge, such evaluation offers free-riders no straightforward means of evasion without producing a genuinely useful marginal contribution. Nevertheless, conventional Shapley-value methods typically quantify utility through aggregate performance changes and may therefore overlook how individual clients expand or stabilize class-specific knowledge.

\subsection{Shapley-Based Contribution Valuation}
\label{subsec:related_shapley}

Shapley value was first introduced in cooperative game theory in 1953
to allocate coalition payoffs according to each player's average marginal
contribution across all participation orders. In federated learning, Shapley-based valuation has been used to assess
participants' contributions and support incentive allocation.
Song et al. studied profit allocation using contribution estimates
obtained from coalition models reconstructed with recorded gradients~\cite{song2019profit}.
Wang et al. introduced federated Shapley values that accumulate
round-specific contributions while accounting for the sequence of
participation~\cite{wang2020principled}.
To reduce evaluation costs, Liu et al. proposed GTG-Shapley, combining
gradient-based model reconstruction, guided sampling, and truncation
within and across rounds~\cite{liu2022gtg}.
These studies address contribution attribution and its computational
feasibility in collaborative training.

Narrowing the discussion to Shapley-value-based free-rider defense in federated learning, Jin et al. demonstrated that small fabricated updates may mitigate the effects of client heterogeneity and even improve coalition utility~\cite{jin2026svrfl}. Accordingly, their SVRFL method combines Shapley-value-based contribution estimates with model-distance information to distinguish genuine participation from strategically fabricated updates, which makes SVRFL more of an indicator-based detection. This finding indicates that a positive marginal utility alone does not necessarily verify that an update results from authentic local training.

Beyond the inability of marginal utility to certify authentic local training, conventional Shapley-based evaluation often summarizes a client’s contribution using a single utility aggregated across all classes. For a fixed coalition construction, if the overall utility is a weighted sum of class-specific utilities, the linearity of the Shapley value implies that a client’s overall contribution is the corresponding weighted sum of its class-wise contributions. Consequently, substantially different class-wise contribution profiles may produce the same aggregate Shapley value. A single score can therefore conceal how an update’s benefits or harms are distributed across classes, suggesting that cross-class contribution patterns may provide an additional signal for free-rider detection.

Prior studies have demonstrated the value of class-sensitive contribution evaluation, although they were not designed specifically for free-rider detection. Schoch et al. proposed CS-Shapley, which distinguishes the in-class and out-of-class effects of individual training examples for data valuation~\cite{schoch2022cs}. In federated learning, Yang et al. developed FedMS, which computes class-wise client Shapley values to address client selection problem using class-difficulty weights~\cite{yang2024fedms}. Tastan et al. proposed ShapFed, which approximates client contributions through class-specific alignment of final-layer parameters or gradients and uses the resulting estimates for weighted aggregation and personalization~\cite{tastan2024shapfed}. Collectively, these studies establish the feasibility and utility of evaluating contributions at class granularity.

Building on this foundation, we examine class-wise contribution dispersion as a signal for identifying free-riders in federated classification. In this setting, the reference dataset held by the server is partitioned by class to define a separate utility function for each. The resulting class-wise Shapley values form a contribution vector for each client, and the dispersion of this vector captures how unevenly the client contributes across classes. Our experiments reveal distinct dispersion patterns between honest clients and the evaluated free-rider strategies. This finding motivates CSDD (Class-wise Shapley Contribution Dispersion), which identifies free-riders by examining the cross-class variation in their contributions rather than relying solely on aggregate utility.

\section{System Model and Problem Formulation}
\label{sec:system_problem}

\subsection{Federated Classification Setting}
\label{subsec:federated_setting}

We consider a server-coordinated horizontal federated learning system that performs a classification task. The system comprises a client set \(\mathcal N=\{1,\ldots,N\}\), where each client \(i\) holds a private dataset \(D_i\). Clients collaboratively train a model over the class set \(\mathcal C=\{1,\ldots,C\}\). Our study covers both independent and identically distributed (IID) and non-IID data partitions. Under IID partitioning, client data are drawn from the same distribution. Under non-IID partitioning, class proportions may differ across clients, and some clients may lack examples of certain classes.

At each round \(t\), the server randomly selects a participating subset \(\mathcal S_t\subseteq\mathcal N\) and sends the global model \(w_t\) to the selected clients. Honest clients perform the prescribed local training and submit the corresponding updates. Let \(\Delta^{\mathrm{up}}_{i,t}\) denote the update actually received by the server. Aggregation is expressed as
\begin{equation}
w_{t+1}
=
w_t+\sum_{i\in\mathcal S_t}
p_{i,t}\Delta^{\mathrm{up}}_{i,t},
\label{eq:system_aggregation}
\end{equation}
where \(p_{i,t}\geq0\) is the protocol-specified aggregation weight and \(\sum_{i\in\mathcal S_t}p_{i,t}=1\). Random client selection is applied to reduce communication and computational overhead by limiting the number of clients participating in each round.

The server can inspect and record updates from each participating clients in each round for sake of contribution evaluation. We also assume that the server hold a small labeled reference set \(\mathcal R\) covering all task classes, which provides a common basis for evaluating client submissions on the classification task. This setting has been widely accpeted in the literature~\cite{cao2021fltrust,liu2022gtg,yang2024fedms}. The reference set is partitioned by label into \(\mathcal R_c=\{(x,y)\in\mathcal R:y=c\}\), with each subset used to evaluate predictive performance on its corresponding class. 

\begin{figure*}[!t]
\centering
\includegraphics[width=\textwidth]{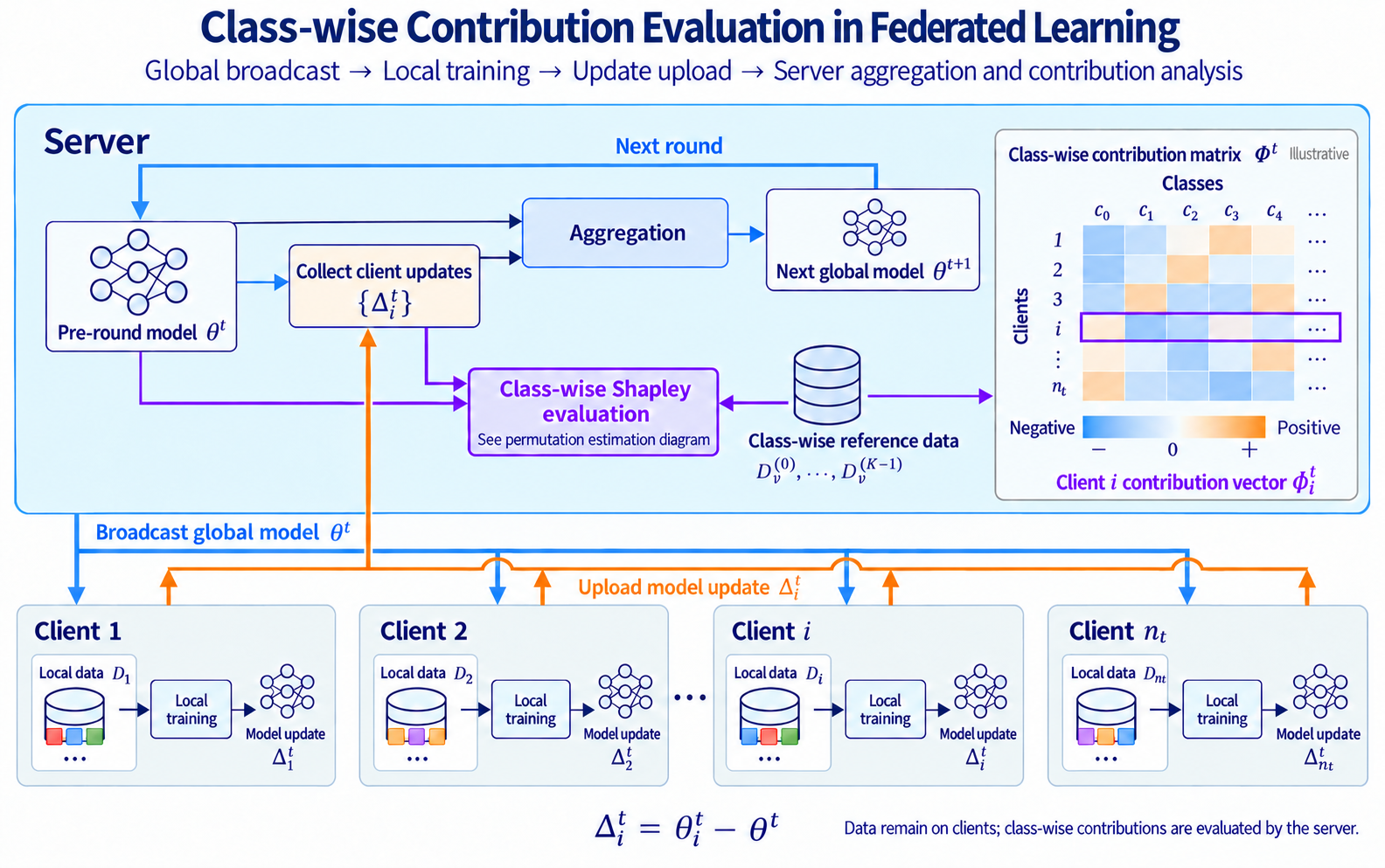}
\caption{Federated training and server-side class-wise contribution evaluation. The server broadcasts the global model, and clients perform local training and upload their updates while keeping their data local. The server then aggregates the received updates to renew the global model for the next round. Meanwhile, with the help of its own reference local dataset, the server also evaluates contributions across clients and classes, as illustrated by the matrix on the right side of the figure.}
\label{fig:csdd_framework_detail}
\end{figure*}

Figure~\ref{fig:csdd_framework_detail} provides a structural view of the federated setting and the server-side contribution evaluation described above.

\subsection{Threat Model}
\label{subsec:csdd_threat_model}

The system is subject to free-rider attacks, i.e., at subset \(\mathcal A\subset\mathcal N\) of nodes are free-riders, which may fabricate model updates while still retaining access to benefits such as the collaborative model. The identity of the free-riders is unknown to the server. We assume that the free-riders are omniscient, i.e., they have control over their local execution and outgoing messages, can exploit available global models and their history, and may know the public aggregation and defense mechanisms. We adopt the selfish model in this paper and assume that attackers possess some genuine data and can utilize it. We do not assume access to other clients' private data, individual updates, or confidential server-side evaluation information. The server and its reference data are assumed to be uncompromised; server compromise and reference data poisoning are outside the scope of this study. Throughout this paper, we focus on three existing attacks, DFR, SDFR, AFR, which are reviewed below, along with one novel attack designed in Section \ref{sec:tffr_attack}.

\paragraph{Disguised Free-Rider (DFR).}
DFR adds Gaussian perturbations to the received global model to mimic parameter changes caused by local training~\cite{fraboni2021freerider}. Its uploaded update can be expressed as
\begin{equation}
\widetilde{\Delta}^{\mathrm{DFR}}_{i,t}
=
\sigma_0t^{-\gamma}z_{i,t},
\label{eq:threat_dfr}
\end{equation}
where \(z_{i,t}\sim\mathcal N(0,I_d)\) is \(d\)-dimensional standard Gaussian noise, \(\sigma_0\) is the initial noise scale, and \(\gamma>0\) controls its decay. The initial scale can be estimated from early observed global-model changes. The perturbation magnitude decreases over rounds to mimic the reduction in update magnitude as training approaches convergence. Global-model changes calibrate the noise amplitude; the forged update direction is determined by random noise.

\paragraph{Scaled Delta Free-Rider (SDFR).}
SDFR constructs updates using the direction and magnitude trend of recent global-model changes~\cite{zhu2021advanced}. Let \(h_{i,t}\) and \(h^-_{i,t}\) denote the newer and older differences computed from the three most recently observed global models available to the attacker. With sufficient history and \(\|h^-_{i,t}\|_2>\varepsilon\), its core construction is
\begin{equation}
\widetilde{\Delta}^{\mathrm{SDFR}}_{i,t}
=
\frac{\|h_{i,t}\|_2}
{\|h^-_{i,t}\|_2+\varepsilon}
h_{i,t},
\label{eq:threat_sdfr}
\end{equation}
where \(\varepsilon>0\) is a numerical stabilization term. The attack retains the direction of the newer global difference and rescales it by the ratio of the newer and older difference norms, extrapolating the trend in update magnitude. Because global-model history already reflects aggregated federated training, the attacker can generate an update aligned with the overall optimization direction without using its genuine local update from the current round.

\paragraph{Advanced Free-Rider (AFR).}
AFR augments the scaled-delta update from SDFR with calibrated Gaussian perturbations on randomly selected parameter coordinates to mimic client-specific deviations from the global average update~\cite{zhu2021advanced}. Its structure can be expressed as
\begin{equation}
\widetilde{\Delta}^{\mathrm{AFR}}_{i,t}
=
\widetilde{\Delta}^{\mathrm{SDFR}}_{i,t}
+\tau_{i,t}(M_{i,t}\odot z_{i,t}),
\label{eq:threat_afr}
\end{equation}
where \(M_{i,t}\in\{0,1\}^{d}\) is a random coordinate mask, \(\odot\) denotes element-wise multiplication, \(z_{i,t}\) is standard Gaussian noise, and \(\tau_{i,t}\) is the noise standard deviation on selected coordinates. The noise scale is determined by the scaled-delta magnitude and prescribed geometric calibration parameters. This construction retains the global optimization trend while introducing random deviations from it, allowing the fabricated update to mimic variation associated with local training.

\subsection{Problem Formulation and Research Objectives}
\label{subsec:csdd_problem_objectives}

This study pursues the following three objectives. 
\begin{itemize}
    \item \textbf{Attack Design.} We aim to determine whether a selfish free-rider can perform genuine local training while withholding the resulting update, submitting a fabricated replacement that reproduces the statistical or NN-typed evidence existing defenses rely on.
    \item \textbf{Novel Contribution Evaluation Method.} We aim to develop a contribution evaluation mechanism that measures the task-specific effects of uploaded updates across classes, rather than their resemblance to honest behavior. This should provide reliable evidence for detecting free-riders who separate training evidence from the submitted model.
    \item \textbf{Adaptiveness.} We aim to assess the discriminative ability of the resulting detection method under IID and varying non-IID partitions, across fabrication strategies and attacker proportions, and to examine whether it generalizes across different types of classification tasks.
\end{itemize}

\section{Vulnerability Analysis of Existing Free-Rider Defenses}
\label{sec:tffr_attack}

Motivated by selfish free-riders, we develop an adaptive attack that exploits existing defenses’ reliance on reproducible statistical proxies. The attacker first trains on genuine data to learn defense-relevant update statistics and then fabricates uploads that mimic these statistics without performing the prescribed local training. This attack tests whether representative defenses can distinguish genuine knowledge contributions from statistical imitation across different attacker ratios and data-heterogeneity settings.

\subsection{Attack Design}
\label{subsec:tffr_design}

We consider a Train-and-Forge Free-Rider (TFFR) attack in which a client performs genuine local training but withholds the resulting update and submits a defense-aware fabrication in its place. The attacker seeks continued access to the global model while avoiding the authentic private-data contribution required by the federated learning protocol. Unlike conventional free-riders that aim primarily to save computation, TFFR is motivated by limiting the information exposed through the submitted update and is therefore willing to perform local training.

The attacker controls its local computation and outgoing messages. It has access to its private dataset, intermediate training states, genuine local updates, previously received global models, and the publicly specified defense mechanism. It may use this information to approximate the indicators examined by the defense. However, it has no access to other clients’ private data or individual updates, or to confidential server-side information.

At communication round \(t\), client \(i\) receives the global model \(w_t\) and performs the prescribed local training on its private dataset \(D_i\), producing
\begin{equation}
\Delta^{\mathrm{train}}_{i,t}
=
\operatorname{LocalTrain}(w_t,D_i)-w_t.
\label{eq:tffr_training}
\end{equation}

Rather than submitting \(\Delta^{\mathrm{train}}_{i,t}\), the attacker retains it locally and constructs
\begin{equation}
\widetilde{\Delta}_{i,t}
=
F_{i,t}\!\left(\Delta^{\mathrm{train}}_{i,t}; I_{i,t}\right),
\label{eq:tffr_fabrication}
\end{equation}
where \(F_{i,t}\) is a defense-aware fabrication operator and \(I_{i,t}\) contains the information available to the attacker, including intermediate training states, global-model history, and knowledge of the defense. The genuine training process provides calibration signals—such as update magnitude, direction, variance, and temporal variation—which \(F_{i,t}\) uses to make the fabricated update satisfy the target defense’s detection criteria. The attacker then submits \(\widetilde{\Delta}_{i,t}\) as if it were the prescribed local update.

TFFR exploits the separation between performing local training and submitting its authentic result. Because the server observes only the submitted update and unverified client-reported metadata, it generally cannot determine whether the submission corresponds to the client’s genuine local computation. An attacker can therefore use authentic training to generate plausible statistics or training summaries while replacing the associated update. TFFR directly tests whether a defense verifies the required private-data contribution or merely checks observable features that can be reproduced through calibration and fabrication.

\subsection{TFFR Penetration of Statistical Defenses}
\label{subsec:tffr_wef_evaluation}

Indicator-based defenses treat selected training statistics as evidence of genuine participation. TFFR exploits the lack of verification between such statistics and the submitted model: an attacker can report statistics obtained from genuine local training while replacing the corresponding model upload. This threat is especially relevant to defenses that rely on client-reported training summaries.

Weight-Evolution Frequency (WEF)-Defense evaluates clients by comparing their reported WEF matrices using Euclidean distance, cosine similarity, and average frequency~\cite{chen2024wef}. Let
$\mathcal{W}_t=\{W_{j,t}\}_{j\in S_t}$ denote the WEF matrices reported by clients participating in round \(t\). The deviation score of client \(i\) can be expressed as
\begin{equation}
\operatorname{Dev}_{i,t}=G_i(\mathcal{W}_t),
\label{eq:tffr_wef_score}
\end{equation}
where \(G_i\) is the WEF-Defense scoring function. After local training, an attacker obtains both a trained model and its corresponding WEF matrix \(W_{i,t}\). It can then replace the trained model with a fabricated upload while retaining \(W_{i,t}\). Because the deviation score depends only on the reported WEF matrices, this substitution leaves the current-round score unchanged:
\begin{equation}
\operatorname{Dev}^{\mathrm{fake}}_{i,t}
=
\operatorname{Dev}^{\mathrm{real}}_{i,t},
\label{eq:tffr_wef_invariance}
\end{equation}
provided that all reported WEF matrices remain fixed. Thus, WEF-Defense cannot determine whether the reported matrix corresponds to the submitted model. This invariance applies to the current-round scoring stage; the fabricated upload may still affect subsequent global models and future WEF statistics.

\paragraph{TFFR instantiation.}

We instantiate TFFR using the following method. In each round, each attacked client first performs genuine local training and records the resulting WEF matrix. It then uses the global-model trajectory and Gaussian perturbations to construct an AFR replacement (or relapcement of any other free-rider attacks). Finally, it uploads the fabricated model together with the genuine WEF matrix. The matrix is deliberately retained rather than recomputed from the fabricated model, allowing the attacker to preserve authentic training evidence while substituting the actual contribution.

\paragraph{Experimental setup and metric.}
We evaluate the ability of WEF's Dev score to distinguish TFFR clients on MNIST using LeNet. The experiments involve 20 clients with full participation over 50 training rounds, covering the four data partitions and four attacker fractions shown in Table~\ref{tab:tffr_wef_auc}. 

For each run, we compute client-level ROC-AUC using each client's mean Dev score over the 50 rounds, treating attackers as the positive class and larger scores as more suspicious. Table~\ref{tab:tffr_wef_auc} reports the mean and sample standard deviation of AUC across seeds for each configuration.

\begin{table}[!t]
    \centering
    \caption{Client-level ROC-AUC of the WEF-based Dev score under TFFR. Entries show the mean and, below it, $\pm$ sample standard deviation across seeds.}
    \label{tab:tffr_wef_auc}
    \footnotesize
    \setlength{\tabcolsep}{3pt}
    \renewcommand{\arraystretch}{1.15}

    \begin{tabular*}{\columnwidth}
        {@{}l@{\extracolsep{\fill}}cccc@{}}
        \hline
        \noalign{\vskip 3pt}
        \shortstack{Attacker\\fraction}
        & \shortstack{IID\\\strut}
        & \shortstack{Dirichlet\\$\beta=0.1$}
        & \shortstack{Dirichlet\\$\beta=0.5$}
        & \shortstack{Dirichlet\\$\beta=1.0$} \\
        \hline
        \noalign{\vskip 3pt}
        \shortstack{10\%\\\strut}
        & \shortstack{$0.481$\\$\pm 0.297$}
        & \shortstack{$0.370$\\$\pm 0.310$}
        & \shortstack{$0.389$\\$\pm 0.333$}
        & \shortstack{$0.583$\\$\pm 0.167$} \\[3pt]

        \shortstack{30\%\\\strut}
        & \shortstack{$0.635$\\$\pm 0.084$}
        & \shortstack{$0.544$\\$\pm 0.229$}
        & \shortstack{$0.563$\\$\pm 0.245$}
        & \shortstack{$0.540$\\$\pm 0.173$} \\[3pt]

        \shortstack{50\%\\\strut}
        & \shortstack{$0.520$\\$\pm 0.182$}
        & \shortstack{$0.417$\\$\pm 0.131$}
        & \shortstack{$0.510$\\$\pm 0.026$}
        & \shortstack{$0.543$\\$\pm 0.225$} \\[3pt]

        \shortstack{70\%\\\strut}
        & \shortstack{$0.603$\\$\pm 0.096$}
        & \shortstack{$0.433$\\$\pm 0.077$}
        & \shortstack{$0.349$\\$\pm 0.114$}
        & \shortstack{$0.512$\\$\pm 0.324$} \\[3pt]

        \hline
    \end{tabular*}
\end{table}

\paragraph{Results and interpretation.}
WEF's Dev-based detection exhibits limited discrimination against TFFR. Across the 16 configurations, mean AUC ranges from 0.349 to 0.635, with 11 configurations between 0.4 and 0.6, indicating that the Dev score does not reliably distinguish attacking clients from honest clients. This finding is consistent with the identified limitation of WEF's detection evidence: genuine training statistics can establish that local computation occurred, but cannot ensure that the uploaded model resulted from that computation.

This limitation also suggests challenges for other mathematical heuristic defenses. Methods that rely on training summaries may be vulnerable when genuine evidence can be separated from the uploaded model, whereas methods that directly analyze update statistics or parameter similarity may be challenged by fabricated updates that satisfy their prescribed metrics. Thus, authentic training evidence or plausible update characteristics do not necessarily establish that the client submitted the contribution produced by genuine local training.

\subsection{TFFR Penetration of Nueral Network-typed Defenses}
\label{subsec:neural_contamination}

Neural detectors face a different vulnerability when free-rider submissions enter the observations used for detector fitting. DAGMM jointly learns an autoencoder representation and a Gaussian mixture model from reconstruction features and low-dimensional embeddings~\cite{zong2018dagmm}. STD-DAGMM additionally incorporates the standard deviation of each uploaded update~\cite{lin2019freeriders}.

Let $\mathcal O$ denote the observations used for fitting and
$\gamma_{jk}$ the estimated membership of observation $j$ in
component $k$ of a $K$-component mixture. The estimated weight
of component $k$ is
$
\widehat{\pi}_k
=\frac{1}{|\mathcal O|}
\sum_{j\in\mathcal O}\gamma_{jk}.
$
For a feature vector $z$, the resulting mixture assigns energy
\begin{equation}
E(z)
=-\log\sum_{k=1}^{K}\widehat{\pi}_k
\mathcal N(z;\widehat{\mu}_k,\widehat{\Sigma}_k).
\label{eq:neural_contaminated_energy}
\end{equation}
Here, $z$ contains the learned representation and auxiliary
features, while $\widehat{\mu}_k$ and $\widehat{\Sigma}_k$ are
the estimated component mean and covariance. Larger energy
indicates a more suspicious observation.

TFFR exploits this fitting process by contributing fabricated uploads that are calibrated to resemble legitimate updates. Because the attacker performs genuine local training, it can generate TFFR replacements that preserve plausible update geometry and statistics, including the standard-deviation feature used by STD-DAGMM. As the free-rider fraction increases, these TFFR uploads account for a larger share of the observations used for representation learning and density estimation. If they exhibit recurring patterns, the autoencoder can learn to reconstruct them, while the mixture model can assign them substantial probability mass. TFFR updates may consequently receive low energy despite withholding the prescribed private-data contribution which makes them hard to identify by NN-typed defenses. 

\paragraph{TFFR instantiation.}

The sole difference between TFFR and DFR (resp. SDFR, AFR) is that TFFR performs genuine local training and uses the resulting training signals to calibrate its fabricated upload, whereas DFR (resp. SDFR, AFR) construct their uploads purely from Gaussian perturbations or global-model history without performing any genuine local training. Take SDFR and AFR for instance, in each attacked round, the client first performs genuine local training on its private dataset and obtains the resulting update
\begin{equation}
\Delta_{i,t}^{\mathrm{train}}
=
\mathrm{LocalTrain}(w_t,D_i)-w_t,
\label{eq:tffr_train_update}
\end{equation}
which it retains locally rather than submitting. It then constructs a fabricated replacement calibrated to resemble a legitimate update. Specifically, the attacker computes the latest and older global-model differences $h_{i,t}$ and $h_{i,t}^{-}$ from the global-model history and forms the scaled-delta update
\begin{equation}
\widetilde{\Delta}_{i,t}^{\mathrm{SDFR}}
=
\frac{\|h_{i,t}\|_2}{\|h_{i,t}^{-}\|_2+\epsilon}h_{i,t},
\label{eq:tffr_sdfr}
\end{equation}
to which it adds calibrated Gaussian perturbations on randomly selected coordinates,
\begin{equation}
\widetilde{\Delta}_{i,t}^{\mathrm{AFR}}
=
\widetilde{\Delta}_{i,t}^{\mathrm{SDFR}}
+\tau_{i,t}\bigl(M_{i,t}\odot z_{i,t}\bigr),
\label{eq:tffr_afr}
\end{equation}
where $M_{i,t}\in\{0,1\}^d$ is a random coordinate mask, $z_{i,t}\sim\mathcal N(0,I_d)$ is standard Gaussian noise, and the noise scale $\tau_{i,t}$ is calibrated so that the fabricated update preserves plausible update geometry and statistics, including the standard-deviation feature used by STD-DAGMM. Finally, the client uploads $\widetilde{\Delta}_{i,t}^{\mathrm{AFR}}$ in place of its genuine update,
\begin{equation}
\Delta_{i,t}^{\mathrm{up}}=\widetilde{\Delta}_{i,t}^{\mathrm{SDFR}} \text{  or   } \Delta_{i,t}^{\mathrm{up}}=\widetilde{\Delta}_{i,t}^{\mathrm{AFR}},
\label{eq:tffr_upload}
\end{equation}
allowing the fabricated upload to enter the observations used for detector fitting without any trusted benign set to filter it out. For the sake of clearness, we wrote AFFR attack based on DFR, SDFR, and AFR as TFFR(DFR), TFFR(SDFR), and TFFR(AFR), respectively.

\paragraph{Experimental setup and metric.}
We analyze the existing STD-DAGMM results on MNIST, 20 Newsgroups, and EuroSAT under TFFR(DFR), TFFR(SDFR), and TFFR(AFR). For each dataset, the experiments cover free-rider fractions of 10\%, 30\%, and 50\%, IID and Dirichlet partitions with $\alpha\in\{1.0,0.5,0.1\}$, and five random seeds, yielding 180 runs per dataset. Free riders are the positive class, and higher energy consistently denotes greater suspicion when calculating client-level ROC-AUC.

\begin{table*}[!t]
\centering
\caption{STD-DAGMM client-level ROC-AUC as the free-rider fraction increases.}
\label{tab:neural_ratio_auc}
\begingroup\small
\setlength{\tabcolsep}{5pt}
\renewcommand{\arraystretch}{1.12}
\begin{tabular*}{\textwidth}{@{}ll@{\extracolsep{\fill}}ccc@{}}
\toprule
Dataset & Attack & 10\% & 30\% & 50\% \\
\midrule
\multirow{4}{*}{MNIST} & TFFR(DFR) & $0.9972\pm0.0062$ & $0.7690\pm0.1069$ & $0.2930\pm0.1880$ \\
 & TFFR(SDFR) & $1.0000\pm0.0000$ & $0.9333\pm0.0388$ & $0.7125\pm0.0516$ \\
 & TFFR(AFR) & $0.9819\pm0.0206$ & $0.8327\pm0.0764$ & $0.5715\pm0.0822$ \\
 & Macro average & $0.9931\pm0.0069$ & $0.8450\pm0.0647$ & $0.5257\pm0.0937$ \\
\midrule
\multirow{4}{*}{20 Newsgroups} & TFFR(DFR) & $0.9972\pm0.0062$ & $0.5476\pm0.0337$ & $0.0090\pm0.0101$ \\
 & TFFR(SDFR) & $0.8375\pm0.0360$ & $0.0762\pm0.0477$ & $0.0000\pm0.0000$ \\
 & TFFR(AFR) & $0.7944\pm0.0206$ & $0.0238\pm0.0276$ & $0.0000\pm0.0000$ \\
 & Macro average & $0.8764\pm0.0162$ & $0.2159\pm0.0167$ & $0.0030\pm0.0034$ \\
\midrule
\multirow{4}{*}{EuroSAT} & TFFR(DFR) & $0.9944\pm0.0124$ & $0.9095\pm0.0363$ & $0.0380\pm0.0164$ \\
 & TFFR(SDFR) & $0.9889\pm0.0152$ & $0.0000\pm0.0000$ & $0.0000\pm0.0000$ \\
 & TFFR(AFR) & $0.8889\pm0.0520$ & $0.3976\pm0.1327$ & $0.0740\pm0.0321$ \\
 & Macro average & $0.9574\pm0.0192$ & $0.4357\pm0.0477$ & $0.0373\pm0.0095$ \\
\bottomrule
\end{tabular*}
\endgroup
\par\smallskip\begin{minipage}{\textwidth}\footnotesize For each seed, AUC is averaged over four data partitions; macro averages additionally include all three attacks. Entries report the mean $\pm$ sample SD across five seeds. EuroSAT uses 29 complete finite scoring rounds per run, except one AFR run (50\%, $\alpha=0.1$, seed 78) with 12.\end{minipage}
\end{table*}

\paragraph{Results and interpretation.}
Table~\ref{tab:neural_ratio_auc} shows a pronounced decline in aggregate ranking performance. As the free-rider fraction increases from 10\% to 50\%, macro-AUC falls from 0.9931 to 0.5257 on MNIST, from 0.8764 to 0.0030 on 20 Newsgroups, and from 0.9574 to 0.0373 on EuroSAT. All nine dataset--attack means decrease over this range, although the extent varies: at 50\%, MNIST retains an AUC of 0.7125 under SDFR but reaches only 0.2930 under DFR.

The near-zero AUCs on 20 Newsgroups and EuroSAT indicate a reversal of the intended energy ordering: free riders tend to receive lower suspicion scores than honest clients. This reversal is consistent with TFFR contamination during detector fitting, where fabricated uploads resembling legitimate updates dominate the learned representation and density estimates. Thus, the original high-energy detection rule becomes unreliable even when the two groups remain separable in the opposite direction.

\section{Methodology}
\label{sec:csdd_methodology}

The preceding analysis shows that neither indicator-based nor neural-network-based defenses can reliably distinguish genuine participation from fabricated uploads. These failures share a common root: both branches assess whether an update looks legitimate rather than whether it contributes knowledge to the global model. 

In this section, we introduce CSDD: Class-wise Shapley Contribution Dispersion, an algorithm for free-rider identification that quantifies each client's marginal contribution to every class, measures the cross-class dispersion of these contributions, and aggregates it over participation rounds to produce a suspicion score that distinguishes free riders from honest clients without relying on update similarity or reported training traces in statistics-based detectors, or contamination and scalability weaknesses of neural network-based approaches.

\subsection{Design Rationale and Overview}
\label{subsec:csdd_overview}

CSDD evaluates how a client's uploaded update contributes across task classes and uses the dispersion of these contributions to characterize free-rider behavior. Traditional applications of the Shapley value in federated systems~\cite{wang2020principled,liu2022gtg} suffer from a critical limitation: they summarize a client's update with a single scalar contribution value. Such aggregation obscures how the update's effects are distributed across individual classes.

To overcome this problem, we stick to the key observation that genuine local updates can produce different effects across classes because of finite-sample variation, class difficulty, and optimization dynamics, with client-specific class proportions introducing further variation under non-IID partitioning. Forged updates constructed from random perturbations or global-model changes may exhibit different class-wise contribution patterns but intrinsically lacks contribution to any knowledge unit like a class in a classification problem. These considerations motivate examining contribution dispersion under both IID and non-IID settings, without assuming that either setting guarantees separation between honest clients and free riders.

\begin{figure}[!tb]
\centering
\resizebox{0.98\linewidth}{!}{%
\begin{tikzpicture}[
  font=\sffamily\scriptsize,
  line cap=round,line join=round,
  frame/.style={draw=black!35,rounded corners=3pt,line width=.5pt},
  box/.style={draw=black!50,rounded corners=2pt,fill=white,
    align=center,inner sep=4pt,line width=.5pt},
  stage/.style={box,draw=blue!45!black,text width=6.45cm,
    minimum height=.72cm},
  flow/.style={-{Latex[length=1.6mm]},line width=.65pt},
  csddflow/.style={flow,draw=blue!50!black}
]
\draw[frame,fill=black!2] (-3.75,.10) rectangle (3.75,1.90);
\node[font=\sffamily\small\bfseries] at (0,1.62)
  {Selected clients \(\mathcal S_t\)};
\foreach \x/\lab in {-2.35/i_1,0/i_j,2.35/i_{m_t}} {
  \draw[box] (\x-.48,.78) rectangle (\x+.48,1.31);
  \draw[fill=black!8,draw=black!50,line width=.5pt]
    (\x-.48,.78)--(\x-.62,.65)--(\x+.62,.65)--(\x+.48,.78)--cycle;
  \node at (\x,.37) {Client \(\lab\)};
}
\node at (-1.16,.99) {\(\cdots\)};
\node at (1.16,.99) {\(\cdots\)};

\draw[frame,fill=blue!2] (-3.75,-.85) rectangle (3.75,-10.35);
\node[font=\sffamily\small\bfseries] at (0,-1.13) {Server};
\node[box,text width=6.45cm,minimum height=.78cm] (received) at (0,-1.98)
  {Pre-round model \(w_t\) and received updates\\
   \(\{\Delta^{\mathrm{up}}_{i,t}:i\in\mathcal S_t\}\)};

\draw[flow] (-2.35,-1.57)--(-2.35,.10);
\node[anchor=west,fill=white,inner sep=2pt] at (-2.20,-.37)
  {Broadcast \(w_t\)};
\draw[flow] (2.35,.10)--(2.35,-1.57);
\node[anchor=east,fill=white,inner sep=2pt] at (2.20,-.37)
  {Upload \(\Delta^{\mathrm{up}}_{i,t}\)};

\node[box,text width=6.45cm,minimum height=.60cm] (fed) at (0,-3.02)
  {Training: sample-weighted FedAvg \(\longrightarrow w_{t+1}\)};
\draw[flow] (received)--(fed);

\node[font=\sffamily\scriptsize\bfseries,text=blue!45!black]
  at (0,-3.65) {CSDD contribution evaluation};
\node[stage] (coal) at (0,-4.28)
  {\textbf{1\quad Construct coalition models}\\
   Equal client weights: \(w_{t,S}\)};
\draw[csddflow] (received.west)--(-3.58,-1.98)
  --(-3.58,-4.28)--(coal.west);

\node[stage,minimum height=1.35cm] (utility) at (0,-5.73)
  {\textbf{2\quad Evaluate class-wise utilities}\\[3pt]
   Reference data \(\{\mathcal R_c\}\)\\[2pt]
   Class-wise loss reduction \(v_{t,c}(S)\)};

\draw[csddflow] (coal.south)--(utility.north);

\node[stage] (shapley) at (0,-7.12)
  {\textbf{3\quad Estimate class-wise Shapley values}\\
   Client contribution vector \(\widehat{\boldsymbol\phi}_{i,t}\)};
\node[stage] (variance) at (0,-8.34)
  {\textbf{4\quad Compute within-round dispersion}\\
   Variance across classes: \(V_{i,t}\)};
\node[stage,fill=blue!7,minimum height=.82cm] (score) at (0,-9.64)
  {\textbf{5\quad Average over participation rounds}\\
   \(\overline V_i \longrightarrow\) client suspicion score \(s_i=-\overline V_i\)};
\draw[csddflow] (utility)--(shapley);
\draw[csddflow] (shapley)--(variance);
\draw[csddflow] (variance)--(score);
\end{tikzpicture}%
}
\caption{Client--server interaction and the CSDD scoring workflow. The server uses the same received updates for training aggregation and contribution evaluation. CSDD computes class-wise contributions, measures their within-round variance, and averages this variance over each client's participation rounds. The scores are evaluation outputs and do not modify aggregation weights in the evaluated procedure.}
\label{fig:csdd_overview}
\end{figure}
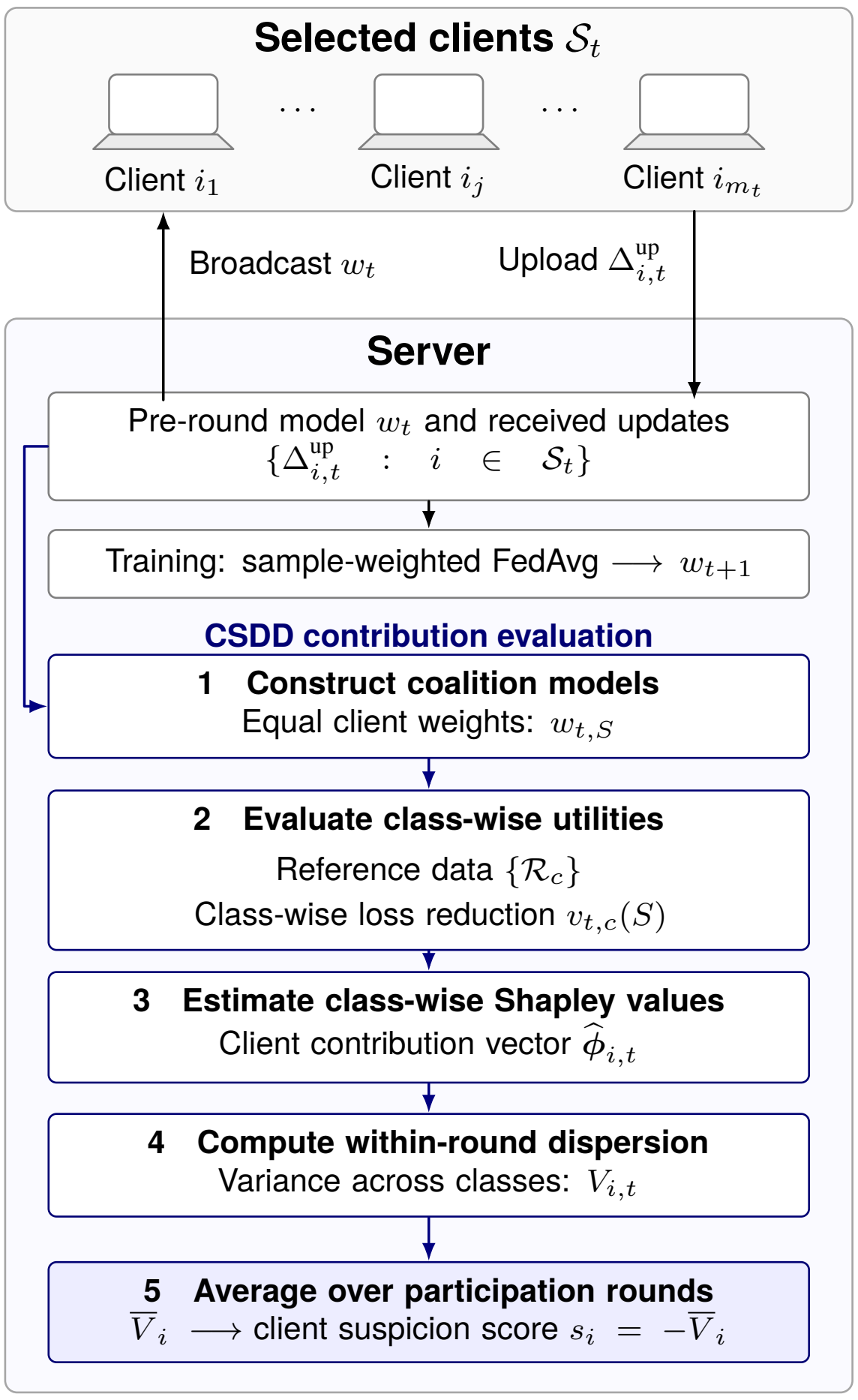

Figure~\ref{fig:csdd_overview} illustrates the interaction between participating clients and the server, together with the server-side CSDD workflow. At round \(t\), the server broadcasts \(w_t\) to the selected clients \(\mathcal S_t\) and receives their submitted updates \(\Delta^{\mathrm{up}}_{i,t}\). These updates are used both to form the next global model and to evaluate client contributions. Contribution evaluation retains \(w_t\) as its common starting point, and its player set consists of all clients participating in that round.

CSDD proceeds through five stages on the server. First, it constructs coalition models by averaging the uploaded updates of coalition members with equal weights. Second, it evaluates each coalition's loss reduction on the class-specific reference subsets \(\{\mathcal R_c\}\). Third, it uses these class-wise utilities to estimate a Shapley contribution vector for each participating client. Fourth, it computes the variance of this vector across classes within the round. Finally, it averages the resulting variances over each client's observed participation rounds to obtain the client score. Reference data enter the utility evaluation, while client scores constitute the output of the contribution-evaluation procedure.

\subsection{Class-wise Coalition Utility}
\label{subsec:csdd_utility}

Let \(m_t=|\mathcal S_t|\) be the number of participating clients at round \(t\), and let \(S\subseteq\mathcal S_t\) denote a coalition. CSDD constructs its evaluation model as
\begin{equation}
w_{t,S}=
\begin{cases}
w_t, & S=\varnothing,\\[2pt]
w_t+\dfrac{1}{|S|}\displaystyle\sum_{j\in S}
\Delta^{\mathrm{up}}_{j,t}, & S\neq\varnothing.
\end{cases}
\label{eq:csdd_coalition}
\end{equation}
All coalition models share the same pre-round starting point \(w_t\). They are constructed from updates already received by the server, so coalition evaluation requires no additional local training. Equal client weights define a common valuation rule for assessing uploaded updates. The actual training aggregation retains its sample-size weights \(p_{i,t}=|D_i|/\sum_{j\in\mathcal S_t}|D_j|\). Consequently, the full-coalition evaluation model \(w_{t,\mathcal S_t}\) need not equal \(w_{t+1}\); the valuation game and the training aggregation use different weighting rules.

For each class \(c\in\mathcal C\), the server computes the mean cross-entropy loss on the nonempty reference subset \(\mathcal R_c\):
\begin{equation}
L_c(w)=\frac{1}{|\mathcal R_c|}
\sum_{(x,y)\in\mathcal R_c}\ell(f_w(x),y),
\label{eq:csdd_class_loss}
\end{equation}
where \(f_w\) is the classification model and \(\ell\) is the cross-entropy loss. The class-wise utility of coalition \(S\) is its loss reduction relative to the pre-round model:
\begin{equation}
v_{t,c}(S)=L_c(w_t)-L_c(w_{t,S}).
\label{eq:csdd_utility}
\end{equation}
Thus, \(v_{t,c}(\varnothing)=0\). Positive utility indicates reduced reference loss for class \(c\), while negative utility indicates increased loss. Class-specific evaluation retains effects that can be obscured by averaging performance across classes. Each utility is evaluated from the submitted updates and server reference data, without using a client's reported training effort or attack identity.

\begin{figure*}[!t]
\centering
\includegraphics[width=\textwidth]{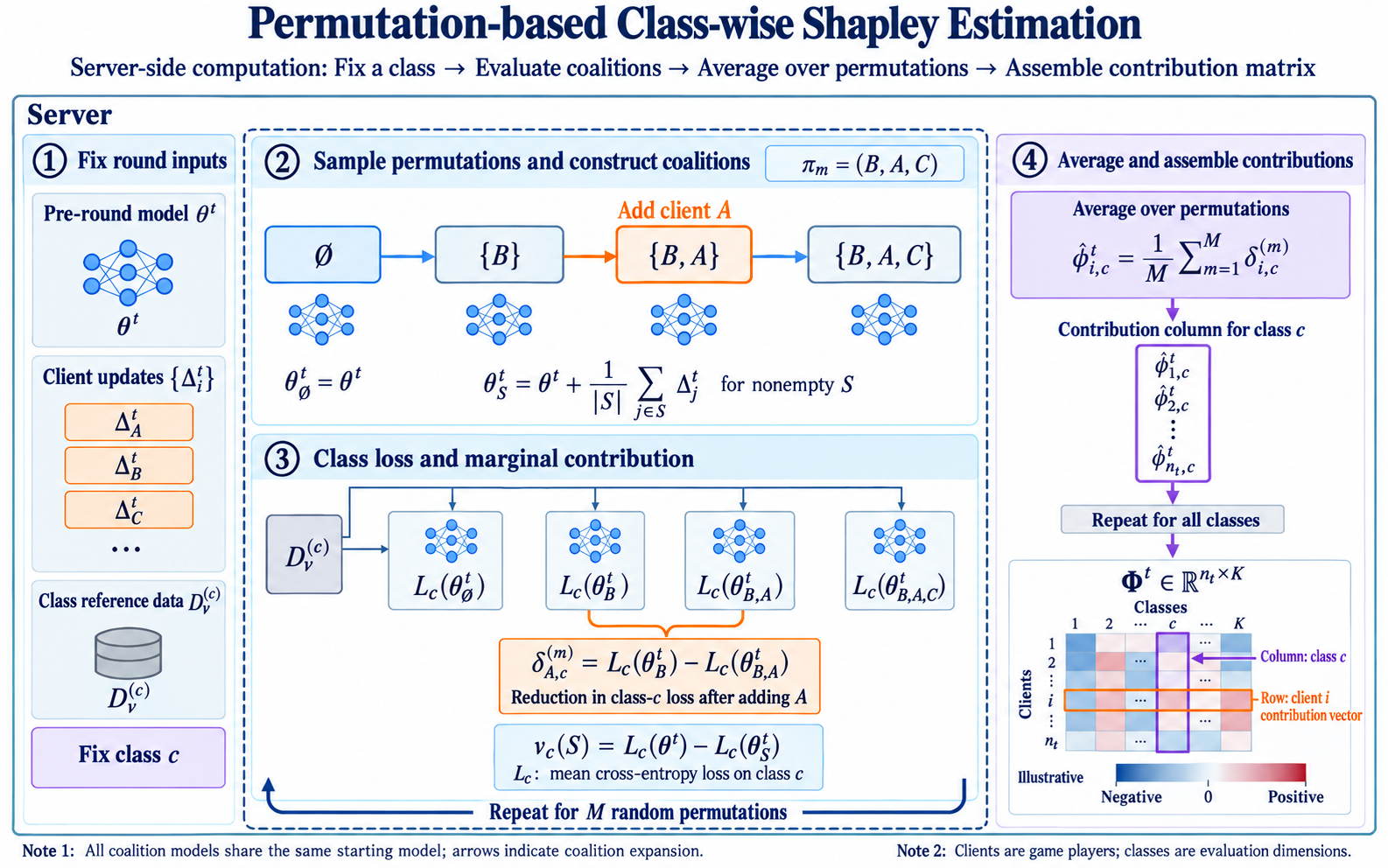}
\caption{Permutation-based class-wise Shapley estimation, illustrated with clients $A$, $B$, and $C$. Each coalition model is reconstructed independently from the same pre-round model; chain arrows indicate coalition expansion. Loss reductions yield signed marginal contributions, which are averaged across permutations and assembled into a client--class matrix. The notation follows Fig.~\ref{fig:csdd_framework_detail}; clients are the game players and classes are evaluation dimensions. This diagram illustrates the equal-weight coalition rule in Eq.~\eqref{eq:csdd_coalition}.}
\label{fig:csdd_shapley_detail}
\end{figure*}

\subsection{Class-wise Shapley Estimation}
\label{subsec:csdd_shapley}

For the game defined by \(v_{t,c}\), the Shapley contribution of client \(i\in\mathcal S_t\) is
\begin{equation}
\begin{aligned}
\phi_{i,t,c}
={}&\sum_{S\subseteq\mathcal S_t\setminus\{i\}}
\frac{|S|!\,(m_t-|S|-1)!}{m_t!}\\[-2pt]
&\quad{}\times
\bigl[v_{t,c}(S\cup\{i\})-v_{t,c}(S)\bigr].
\end{aligned}
\label{eq:csdd_exact_shapley}
\end{equation}
The bracketed term measures the change in class-\(c\) utility when client \(i\) joins coalition \(S\). The coefficient weights this marginal effect according to the Shapley definition~\cite{shapley1953value}. Averaging across coalition contexts accounts for interactions among uploaded updates instead of evaluating each update only in isolation.

To avoid enumerating all coalitions, CSDD uses permutation-based Monte Carlo estimation~\cite{ghorbani2019data}. For each round and class, it samples \(M\) independent uniform permutations \(\pi_{t,c}^{(1)},\ldots,\pi_{t,c}^{(M)}\) of the entire participating set \(\mathcal S_t\). Let \(P_i^\pi\) denote the clients preceding \(i\) in permutation \(\pi\). The estimate is
\begin{equation}
\begin{aligned}
\widehat\phi_{i,t,c}
=\frac{1}{M}\sum_{k=1}^{M}\Bigl[
&v_{t,c}\bigl(P_i^{\pi_{t,c}^{(k)}}\cup\{i\}\bigr)\\
-&v_{t,c}\bigl(P_i^{\pi_{t,c}^{(k)}}\bigr)
\Bigr].
\end{aligned}
\label{eq:csdd_mc_shapley}
\end{equation}
Each permutation includes all \(m_t\) participating clients, and its successive prefixes provide their marginal contributions. Permutation sampling changes the coalition contexts used for estimation; it does not select another subset of clients for evaluation.

The implementation samples permutations separately for each class using reproducible random seeds. Within a round and class, it caches utility values by coalition membership, so repeated coalitions reuse their previous evaluations. The cache is reset for each class and round. Contributions retain their signs: a negative estimate means that adding the client increases the class-specific loss on average over the sampled contexts. The budget \(M\) controls estimation cost and sampling accuracy; finite-sample estimation error can also affect the dispersion computed from these estimates.

Figure~\ref{fig:csdd_shapley_detail} illustrates the coalition prefixes and class-wise marginal contributions used in the permutation estimator.

\subsection{Contribution Dispersion and Client Scoring}
\label{subsec:csdd_scoring}

For each participating client, CSDD forms the contribution vector
\(\widehat{\boldsymbol\phi}_{i,t}
=(\widehat\phi_{i,t,1},\ldots,\widehat\phi_{i,t,C})\).
It measures within-round class-wise dispersion using the population variance:
\begin{equation}
\begin{aligned}
\mu_{i,t}&=\frac{1}{C}\sum_{c=1}^{C}\widehat\phi_{i,t,c},\\
V_{i,t}&=\frac{1}{C}\sum_{c=1}^{C}
\bigl(\widehat\phi_{i,t,c}-\mu_{i,t}\bigr)^2.
\end{aligned}
\label{eq:csdd_variance}
\end{equation}
Here, \(\mu_{i,t}\) is the client's mean contribution across classes, and \(V_{i,t}\) measures how unevenly its contributions are distributed around that mean. The denominator is \(C\), because all task classes are included as evaluation dimensions. The calculation uses the raw signed contributions, without clipping negative values, taking absolute values, or normalizing the vector. It therefore preserves the observed scale of cross-class differences. A large variance alone does not establish that an update is beneficial overall, since dispersion and contribution magnitude describe different properties.

Under partial participation, a client is observed only in selected rounds. Let
\(\mathcal T_i=\{t\in\{1,\ldots,T\}:i\in\mathcal S_t\}\),
where \(T\) is the observation horizon. For \(|\mathcal T_i|>0\), define
\begin{equation}
\begin{aligned}
\overline V_i&=\frac{1}{|\mathcal T_i|}
\sum_{t\in\mathcal T_i}V_{i,t},\\
s_i&=-\overline V_i.
\end{aligned}
\label{eq:csdd_client_score}
\end{equation}
Each observed round receives equal weight. Computing variance before temporal averaging preserves each round's cross-class differences; averaging the class-wise contributions first could cancel differences whose directions change over time. Rounds in which a client does not participate contribute no observations and are not filled with zeros. A client with no observed participation remains unscored.

The sign convention in Eq.~\eqref{eq:csdd_client_score} assigns higher suspicion scores to lower average dispersion. This is the fixed scoring direction used to assess the proposed signal, not a guarantee that every free rider has lower dispersion than every honest client. Attack identities are not inputs to the score. The evaluated procedure produces client-level evidence for free-rider identification without feeding scores back into client sampling or model aggregation; no automatic exclusion or reweighting rule is introduced here.

\subsection{Algorithm Overview and Computational Complexity}
\label{subsec:csdd_algorithm}

Algorithm~\ref{alg:csdd} presents the complete scoring procedure integrated with the federated training loop. The server retains \(w_t\) for contribution evaluation while forming the actual next-round model from the same uploaded updates. For each class, it evaluates the reference loss of \(w_t\) once, accumulates marginal utilities along sampled permutations, and converts the estimates into client variances. Running sums \(B_i\) and participation counts \(n_i\) are sufficient for temporal aggregation, with \(s_i=-B_i/n_i\) available whenever \(n_i>0\).

\begin{algorithm}[!htbp]
\caption{CSDD: class-wise contribution dispersion scoring}
\label{alg:csdd}
\footnotesize
\begin{algorithmic}[1]
\Require Clients \(\mathcal N\), initial model \(w_1\), horizon \(T\),
class reference sets \(\{\mathcal R_c\}_{c=1}^{C}\), budget \(M\)
\Ensure Scores \(s_i\) for clients with observed participation
\State \(B_i\gets0,\ n_i\gets0\) for every \(i\in\mathcal N\)
\For{\(t=1,\ldots,T\)}
  \State Select \(\mathcal S_t\), distribute \(w_t\), and receive
  \Statex \hspace{\algorithmicindent}
    \(\{\Delta^{\mathrm{up}}_{i,t}:i\in\mathcal S_t\}\)
  \State \(w_{t+1}\gets w_t+\sum_{i\in\mathcal S_t}
    p_{i,t}\Delta^{\mathrm{up}}_{i,t}\)
  \For{\(c=1,\ldots,C\)}
    \State \(b\gets L_c(w_t)\); initialize cache \(Q[\varnothing]\gets0\)
    \State \(\widehat\phi_{i,t,c}\gets0\) for every \(i\in\mathcal S_t\)
    \For{\(k=1,\ldots,M\)}
      \State Sample a uniform permutation \(\pi\) of \(\mathcal S_t\)
      \State \(S\gets\varnothing,\ q\gets0\)
      \For{each client \(i\) in the order of \(\pi\)}
        \State \(S\gets S\cup\{i\}\)
        \If{\(S\) is not in \(Q\)}
          \State Construct \(w_{t,S}\) using Eq.~\eqref{eq:csdd_coalition}
          \State \(Q[S]\gets b-L_c(w_{t,S})\)
        \EndIf
        \State \(\widehat\phi_{i,t,c}\gets
          \widehat\phi_{i,t,c}+Q[S]-q\)
        \State \(q\gets Q[S]\)
      \EndFor
    \EndFor
    \State \(\widehat\phi_{i,t,c}\gets\widehat\phi_{i,t,c}/M\) for all \(i\in\mathcal S_t\)
  \EndFor
  \For{each \(i\in\mathcal S_t\)}
    \State Compute \(V_{i,t}\) using Eq.~\eqref{eq:csdd_variance}
    \State \(B_i\gets B_i+V_{i,t},\quad n_i\gets n_i+1\)
  \EndFor
\EndFor
\State \Return \(s_i=-B_i/n_i\) for \(n_i>0\);
\Statex \hspace{\algorithmicindent} mark clients with \(n_i=0\) as unscored
\end{algorithmic}
\end{algorithm}

Exact coalition enumeration involves \(2^{m_t}\) subsets per class. With \(M\) permutations, the estimator instead queries at most \(Mm_t\) nonempty coalition prefixes per class before accounting for cache reuse. Let \(U_{t,c}\) be the number of distinct nonempty coalitions evaluated for class \(c\). Then
\begin{equation}
U_{t,c}\leq\min\{2^{m_t}-1,\;Mm_t\}.
\label{eq:csdd_cost}
\end{equation}
Including the baseline loss evaluations, a round requires \(C+\sum_{c=1}^{C}U_{t,c}\) evaluations of a model on a class-specific reference subset, giving an \(O(CMm_t)\) evaluation-count upper bound. The bound concerns evaluation counts; runtime also depends on reference-set sizes, model inference, and coalition-model construction. One coalition evaluation produces loss over an entire \(\mathcal R_c\), not over a single example.

Limiting round participation controls the number of players in the valuation game. In the main configuration, all ten selected clients take part in both aggregation and contribution evaluation. Caching further avoids repeated evaluation of identical coalitions within a class. Dispersion computation requires \(O(Cm_t)\) arithmetic operations per round, while temporal aggregation stores one cumulative variance and one participation count per client. CSDD adds server-side evaluation work using existing uploads and does not require additional client training or transmission of local training trajectories.


\section{Experiments}
\label{sec:csdd_experiments}

\subsection{Experimental Setup}
\label{subsec:csdd_exp_setup}

\paragraph{Datasets and models.}
We evaluate CSDD on three classification datasets spanning images and text. For MNIST~\cite{lecun1998gradient}, a ten-class handwritten digit dataset, we use a two-convolutional-layer CNN with a 128-unit hidden layer and 421,642 trainable parameters. For 20 Newsgroups~\cite{lang1995newsweeder}, a twenty-class text dataset, we fully fine-tune pretrained DistilBERT-base-uncased~\cite{sanh2019distilbert} with a twenty-class linear classification head, yielding 66,378,260 trainable parameters in total. For EuroSAT~\cite{helber2019eurosat}, a ten-class satellite image dataset, we train EuroSATGNNet from random initialization. This model contains twelve residual blocks with GroupNorm and SiLU activations and has 480,012 trainable parameters.

\paragraph{Server-side reference sets.}
For each dataset, the server draws a class-balanced reference set from the official test split and excludes those examples from the final test set. We sample 50 examples per class on MNIST and 60 per class on 20 Newsgroups and EuroSAT, yielding reference sets of 500, 1,200, and 600 examples, respectively.

Each CSDD defense experiment is repeated with five distinct random seeds. We report the mean and standard deviation across the five runs.

\paragraph{Federated learning protocol and training settings.}
For all three datasets, we consider IID partitions and class-wise Dirichlet non-IID partitions with $\alpha\in\{1.0,0.5,0.1\}$. Each experiment involves 20 clients, of which 10 are randomly selected in each communication round. The server aggregates the received client updates using sample-size-weighted FedAvg:
\begin{equation}
w_{t+1}
=
w_t+
\sum_{i\in\mathcal S_t}
\frac{|D_i|}{\sum_{j\in\mathcal S_t}|D_j|}
\Delta^{\mathrm{up}}_{i,t},
\end{equation}
where $\mathcal S_t$ is the set of selected clients, $D_i$ is client $i$'s local training set, and $\Delta^{\mathrm{up}}_{i,t}$ is its update received by the server.

MNIST experiments run for 60 communication rounds. Local training uses five mini-batch updates per round with SGD, a learning rate of 0.01, momentum of 0.3, and batch size of 64. The 20 Newsgroups experiments run for 25 rounds and use AdamW with a peak learning rate of $2\times10^{-5}$, weight decay of 0.01, batch size of 8, and a 10\% warm-up followed by linear learning-rate decay. EuroSAT experiments run for 30 rounds and use SGD with a constant learning rate of 0.03, momentum of 0.9, weight decay of $5\times10^{-4}$, and batch size of 64.

Table~\ref{tab:csdd_exp_setup} summarizes the three dataset, model, and training configurations.

\begin{table*}[t]
\centering
\caption{Datasets, models, and federated training settings for CSDD.}
\label{tab:csdd_exp_setup}
\begingroup\footnotesize
\setlength{\tabcolsep}{4pt}
\renewcommand{\arraystretch}{1.15}
\begin{tabularx}{\textwidth}{@{}p{.13\textwidth}p{.22\textwidth}ccXc@{}}
\toprule
Dataset (classes) & Model (parameters) and input
& \shortstack{Clients\\(total/round)} & Rounds
& Local training settings
& \shortstack{Reference\\(per class/total)} \\
\midrule
MNIST (10)
& Two-convolution CNN (421,642); $28\times28$ grayscale
& 20 / 10 & 60
& SGD; lr 0.01; momentum 0.3; batch size 64; five mini-batch updates per round
& 50 / 500 \\
20 Newsgroups (20)
& Pretrained DistilBERT-base-uncased with a 20-class head (66,378,260); up to 512 tokens
& 20 / 10 & 25
& AdamW; peak lr $2\times10^{-5}$; weight decay 0.01; batch size 8; 10\% warm-up followed by linear decay
& 60 / 1,200 \\
EuroSAT (10)
& EuroSATGNNet (480,012); $32\times32$ RGB
& 20 / 10 & 30
& SGD; constant lr 0.03; momentum 0.9; weight decay $5\times10^{-4}$; batch size 64
& 60 / 600 \\
\bottomrule
\end{tabularx}
\endgroup
\end{table*}

\paragraph{Free-rider attack settings.}
We evaluate disguised free-rider (DFR), scaled delta free-rider (SDFR), and advanced free-rider (AFR) attacks at free-rider ratios of 10\%, 30\%, and 50\%, corresponding to 2, 6, and 10 attackers among 20 clients. DFR submits Gaussian perturbations whose scale decays as $t^{-1}$~\cite{fraboni2021freerider}. SDFR scales the latest global-model change using the norm ratio of two consecutive global-model changes~\cite{zhu2021advanced}. AFR builds on SDFR by adding calibrated Gaussian noise to 10\% of randomly selected trainable parameter coordinates~\cite{zhu2021advanced}.

\paragraph{Train-and-forge free-rider attack.}
The train-and-forge free-rider (TFFR) attack separates genuine local training from the model update submitted to the server. Its fabrication step can use different replacement strategies according to the target defense. In this study, we instantiate TFFR with AFR~\cite{zhu2021advanced}: in each attacked round, the client performs genuine local training but submits an AFR-generated model update in place of its trained update. In the MNIST evaluation against WEF, the client reports the WEF matrix produced during genuine training while uploading the AFR-generated model.

\paragraph{Evaluation metric.}
We use client-level ROC-AUC to measure how well each method distinguishes free riders from benign clients. For each run, every client receives one continuous suspicion score $s_i$, and free riders are treated as the positive class. The CSDD score is the negative of the client's mean class-wise Shapley variance over its participation rounds; higher WEF Dev and STD-DAGMM energy scores likewise indicate greater suspicion. Varying the threshold on $s_i$ produces the ROC curve. Its area can be calculated as
\begin{equation}
\begin{aligned}
\mathrm{AUC}
&=
\frac{1}{|\mathcal A|\,|\mathcal B|}
\sum_{i\in\mathcal A}\sum_{j\in\mathcal B}\\
&\qquad \left[
\mathbb{I}(s_i>s_j)
+\frac{1}{2}\mathbb{I}(s_i=s_j)
\right],
\end{aligned}
\end{equation}
where $\mathcal A$ and $\mathcal B$ are the free-rider and benign client sets, respectively. Thus, AUC measures the fraction of free-rider--benign pairs ranked correctly, with ties receiving half credit. We calculate AUC separately for each run before reporting the mean and standard deviation across repeated runs.

\paragraph{Metrics selected for comparison.}
For the baseline comparisons, we calculate ROC-AUC using WEF's Dev statistic~\cite{chen2024wef} and STD-DAGMM's sample energy~\cite{lin2019freeriders}. Dev combines the Euclidean-distance, cosine-similarity, and mean-evolving-frequency measures of WEF matrices, so it represents the information considered by WEF. Sample energy summarizes the anomaly evidence assigned to an update representation by STD-DAGMM's Gaussian mixture model. For CSDD, we use the mean of each client's within-round cross-class Shapley variances over its participation rounds. We negate the CSDD value when calculating AUC so that, for all three selected metrics, higher values indicate greater suspicion.

\subsection{Structure and Separability of Class-wise Contributions}
\label{subsec:csdd_exp_structure}

To examine the class-wise signal used by CSDD, we study MNIST under four displayed attack conditions: DFR, SDFR, AFR, and TFFR. We first inspect client--class Shapley contribution profiles with 30\% free riders. We then track the cumulative mean cross-class variance over the first 40 rounds with 50\% free riders to assess the separation between benign clients and free riders as training proceeds.

\begin{figure*}[!t]
\centering
\includegraphics[width=\textwidth,height=0.74\textheight,keepaspectratio]{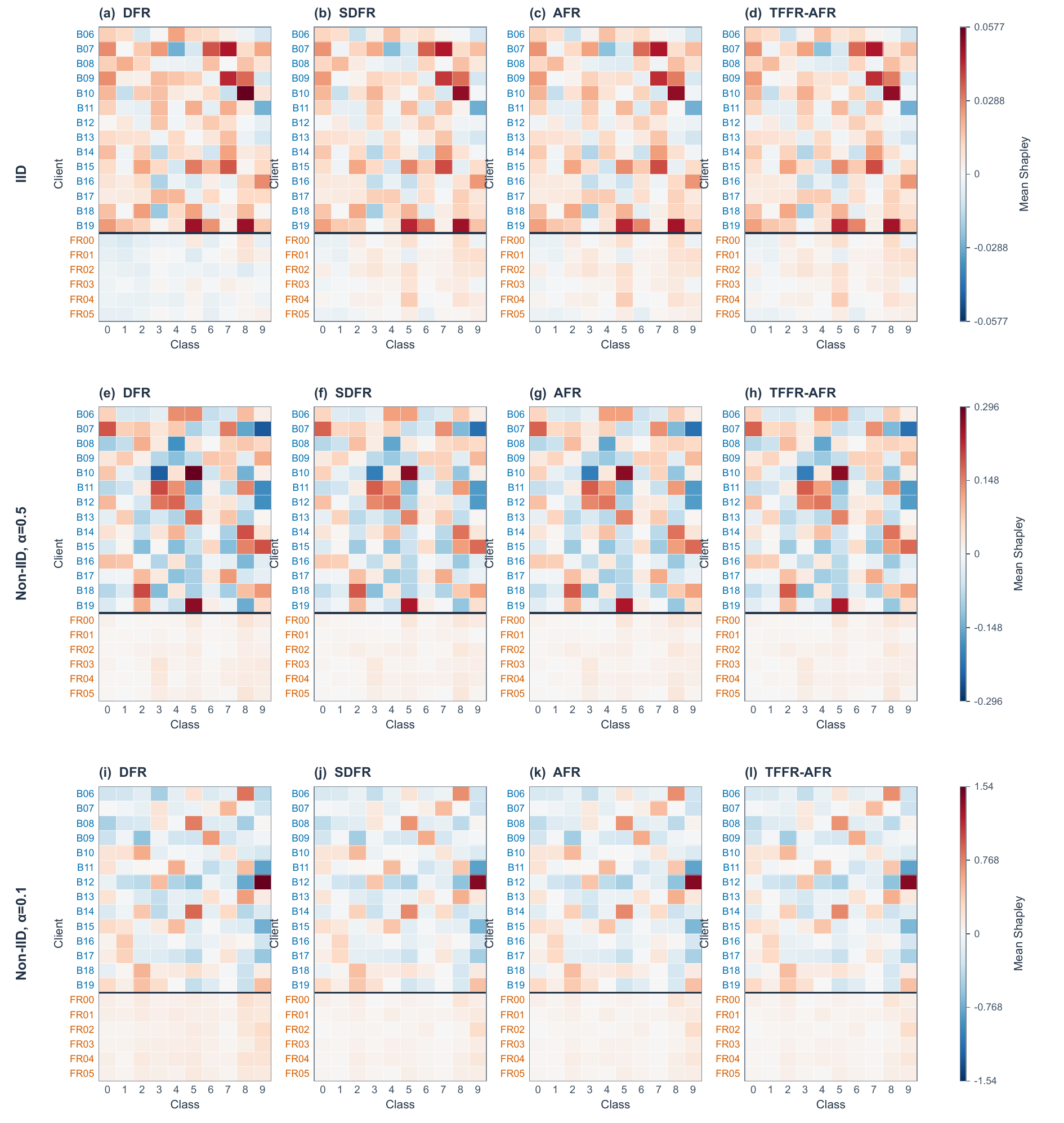}
\caption{Signed mean class-wise Shapley contributions on MNIST with 30\% free riders in a representative run. Rows show IID and Dirichlet $\alpha=0.5$ and $0.1$; columns show DFR, SDFR, AFR, and TFFR. Each cell averages a client's signed contribution over its actual participations. B and FR denote benign clients and free riders, separated by a horizontal line. Each row uses its own color scale.}
\label{fig:csdd_exp_f01}
\end{figure*}

Fig.~\ref{fig:csdd_exp_f01} shows the signed mean contribution of each client to each class. Benign clients display pronounced variation across classes, with distinct positive and negative contributions. Free riders show weaker contributions and more uniform class-wise profiles. The contrast is visible under IID and both Dirichlet partitions. The AFR and TFFR columns exhibit identical contribution patterns.

\begin{figure*}[!t]
\centering
\includegraphics[width=\textwidth]{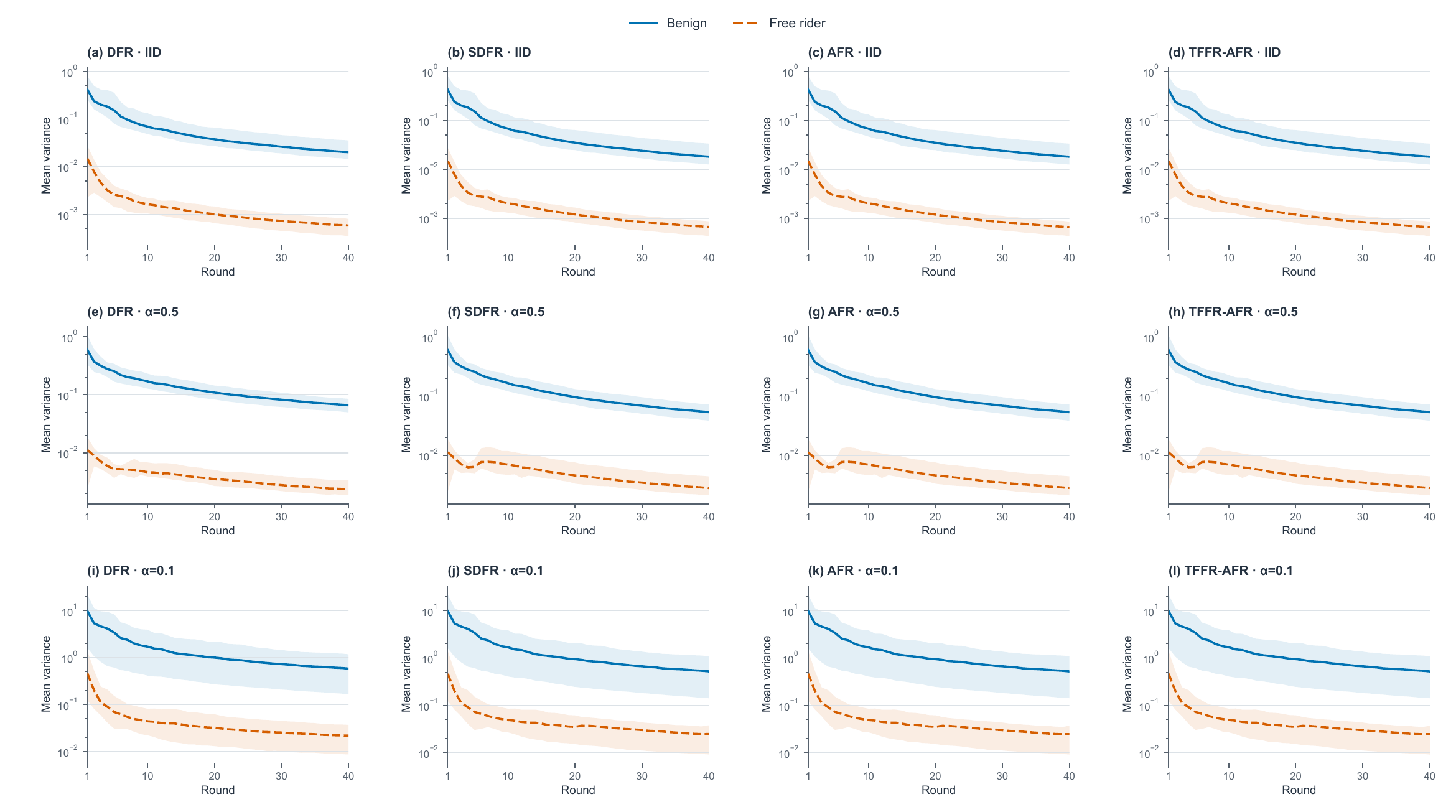}
\caption{Cumulative mean cross-class Shapley variance on MNIST with 50\% free riders over the first 40 rounds. Rows show IID and Dirichlet $\alpha=0.5$ and $0.1$; columns show DFR, SDFR, AFR, and TFFR. Each client's variance is averaged over its actual participations up to each round. Lines show role means averaged across five seeds, and shading shows the range of seed-level role means.}
\label{fig:csdd_exp_f02}
\end{figure*}

Fig.~\ref{fig:csdd_exp_f02} follows the cumulative mean of each client's cross-class Shapley variance. In every panel, the benign-client mean remains above the free-rider mean throughout the first 40 rounds. Both trajectories generally decline as training proceeds, while their separation remains visible under all three data partitions. The AFR and TFFR panels show the same trajectories and shaded ranges.

Together, the figures show that benign clients produce more differentiated class-wise contributions and maintain higher cross-class variance than free riders. This persistent variance gap provides the contribution signal used by CSDD to rank clients for free-rider detection.

\subsection{Core Ranking Results Across Three Datasets}
\label{subsec:csdd_exp_core_results}

\begin{figure*}[!t]
\centering
\includegraphics[width=\textwidth]{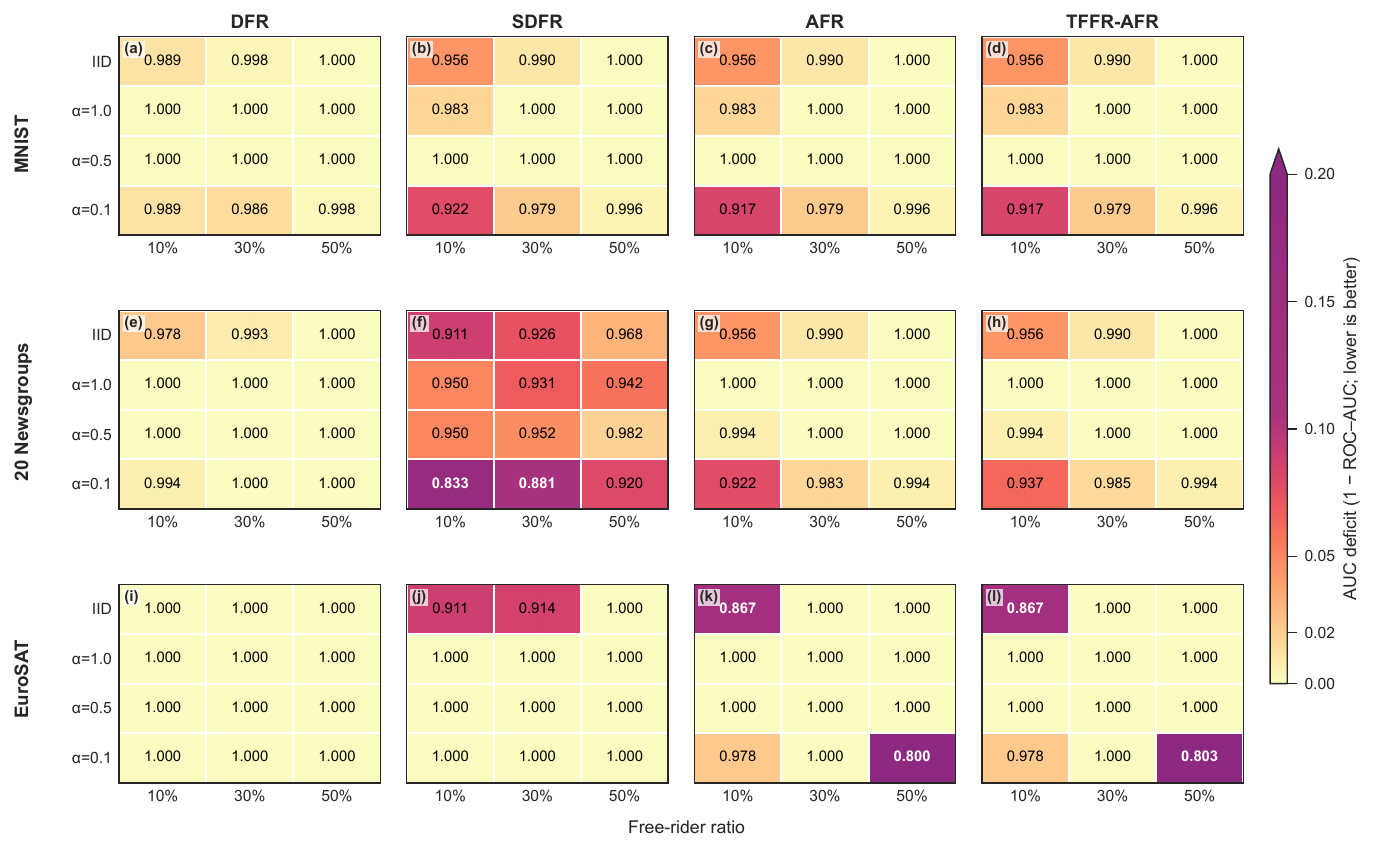}
\caption{Client-ranking ROC-AUC of CSDD using class-wise Shapley contribution dispersion. Rows show MNIST, 20 Newsgroups, and EuroSAT; columns show DFR, SDFR, AFR, and TFFR. Each panel crosses IID and Dirichlet $\alpha=1.0$, $0.5$, and $0.1$ with free-rider ratios of 10\%, 30\%, and 50\%. Numbers denote ROC-AUC and colors encode $1-\mathrm{AUC}$. The DFR, SDFR, and AFR cells report five-run condition means. The TFFR column is an AFR-based display with three adjusted annotations.}
\label{fig:csdd_exp_f03}
\end{figure*}

The preceding analysis reveals distinct class-wise contribution patterns and variance trajectories for benign clients and free riders. We now examine whether the contribution-dispersion score used by CSDD translates this difference into accurate client ranking. Fig.~\ref{fig:csdd_exp_f03} reports ROC-AUC on MNIST, 20 Newsgroups, and EuroSAT. For each dataset and attack column, the heatmap covers IID and three Dirichlet partitions, together with free-rider ratios of 10\%, 30\%, and 50\%. The numbers give the AUC for each condition, while lighter colors indicate higher AUC.

Across the DFR, SDFR, and AFR conditions, the macro-AUC is 0.9891 on MNIST, 0.9709 on 20 Newsgroups, and 0.9853 on EuroSAT. Of the 108 conditions in these three columns, 93 achieve an AUC of at least 0.95, and 65 reach 1.000. These results extend the separation observed in Sec.~\ref{subsec:csdd_exp_structure} from group-level contribution patterns to the ranking of individual clients across image and text classification tasks.

On MNIST, the lowest displayed AUC among the three measured attack columns is 0.917, and 34 of the 36 conditions reach at least 0.95. Under Dirichlet $\alpha=0.5$, all nine combinations of attack type and free-rider ratio achieve 1.000. The largest reductions occur at the 10\% free-rider ratio under $\alpha=0.1$: SDFR yields 0.922 and AFR yields 0.917. At the 50\% ratio, both rise to 0.996. Averaged over attacks and partitions, the MNIST AUC increases from 0.9745 at 10\% to 0.9935 at 30\% and 0.9992 at 50\%. Thus, the class-wise dispersion signal seen in the MNIST visualizations also produces strong client-level ranking over the wider condition matrix.

On 20 Newsgroups, the attack format has a more pronounced effect. DFR remains close to perfect across all partitions and ratios, with a mean AUC of 0.9971 and a minimum of 0.978. AFR has a mean of 0.9867. SDFR is more challenging, with a mean of 0.9289; under $\alpha=0.1$, its AUCs are 0.833, 0.881, and 0.920 at free-rider ratios of 10\%, 30\%, and 50\%, respectively. Under the same partition and ratios, AFR reaches 0.922, 0.983, and 0.994. The difference between SDFR and AFR in these matched conditions shows that detection performance depends on the form of the uploaded update as well as the data partition.

EuroSAT exhibits a different pattern. DFR reaches 1.000 in all 12 conditions, and all DFR, SDFR, and AFR conditions under $\alpha=1.0$ and $\alpha=0.5$ also reach 1.000. Lower values are concentrated in a few combinations: under IID partitioning, SDFR yields 0.911 and 0.914 at the 10\% and 30\% ratios, while AFR yields 0.867 at 10\%. Under $\alpha=0.1$, AFR changes from 0.978 at 10\% to 1.000 at 30\%, then to 0.800 at 50\%. Consequently, the effect of free-rider prevalence differs across attack and partition settings; the lowest-AUC condition on EuroSAT occurs at the highest tested ratio.

The TFFR column closely follows the AFR column, consistent with the AFR-form upload used for TFFR in this study. Their MNIST panels coincide throughout, and the corresponding 20 Newsgroups and EuroSAT panels retain the same overall distribution of high- and lower-AUC conditions. Across the three datasets, the main departures from near-perfect ranking are concentrated in SDFR on 20 Newsgroups and selected AFR conditions on EuroSAT. Overall, the core matrix shows that class-wise contribution dispersion provides CSDD with strong client-ranking ability across the tested image and text tasks, while identifying the dataset--attack combinations in which separation is comparatively weaker.

\subsection{Comparison with WEF and STD-DAGMM}
\label{subsec:csdd_exp_baselines}

The free-rider defenses reviewed in Sec.~\ref{subsec:rw-defenses} fall into two categories: mathematical-heuristic methods and neural-network-based detectors. We select WEF-Defense~\cite{chen2024wef} and STD-DAGMM~\cite{lin2019freeriders} as representative baselines. Their ROC-AUC scores are WEF's Dev and STD-DAGMM's sample energy, respectively; CSDD uses class-wise Shapley contribution dispersion. In the earlier TFFR penetration experiment on the comparatively simple MNIST benchmark, WEF Dev achieved mean AUCs of only 0.349--0.635 across 16 conditions (Sec.~\ref{subsec:tffr_wef_evaluation}). That experiment examined WEF under TFFR. The comparison in this section focuses on DFR, SDFR, and AFR, for which results from all three detection methods are shown across the three datasets.

Table~\ref{tab:csdd_exp_t03} summarizes the overall comparison. CSDD achieves macro-AUCs of 0.9892 on MNIST, 0.9679 on 20 Newsgroups, and 0.9853 on EuroSAT. The corresponding WEF Dev results are 0.6945, 0.6137, and 0.6248, while STD-DAGMM obtains 0.7879, 0.3651, and 0.4768. Relative to the stronger baseline on each dataset, CSDD gains 0.2013, 0.3542, and 0.3604 AUC, respectively. The advantage therefore appears on both image and text tasks and is particularly large on 20 Newsgroups and EuroSAT.

\begin{table}[!t]
\centering
\caption{Macro ROC-AUC of CSDD and the two representative baselines across DFR, SDFR, and AFR. Entries show the mean and sample standard deviation of seed-level macro-AUCs.}
\label{tab:csdd_exp_t03}
\begingroup\footnotesize
\setlength{\tabcolsep}{4pt}
\renewcommand{\arraystretch}{1.12}
\begin{tabular}{@{}lccc@{}}
\toprule
Dataset & CSDD & WEF Dev & STD-DAGMM \\
\midrule
MNIST & \shortstack{$\mathbf{0.9892}$\\$\mathbf{\pm0.0146}$}
      & \shortstack{$0.6945$\\$\pm0.0098$}
      & \shortstack{$0.7879$\\$\pm0.0530$} \\
20 Newsgroups & \shortstack{$\mathbf{0.9679}$\\$\mathbf{\pm0.0340}$}
      & \shortstack{$0.6137$\\$\pm0.0154$}
      & \shortstack{$0.3651$\\$\pm0.0100$} \\
EuroSAT & \shortstack{$\mathbf{0.9853}$\\$\mathbf{\pm0.0161}$}
      & \shortstack{$0.6248$\\$\pm0.0106$}
      & \shortstack{$0.4768$\\$\pm0.0194$} \\
\bottomrule
\end{tabular}
\endgroup
\end{table}

\begin{figure*}[!t]
\centering
\includegraphics[width=\textwidth]{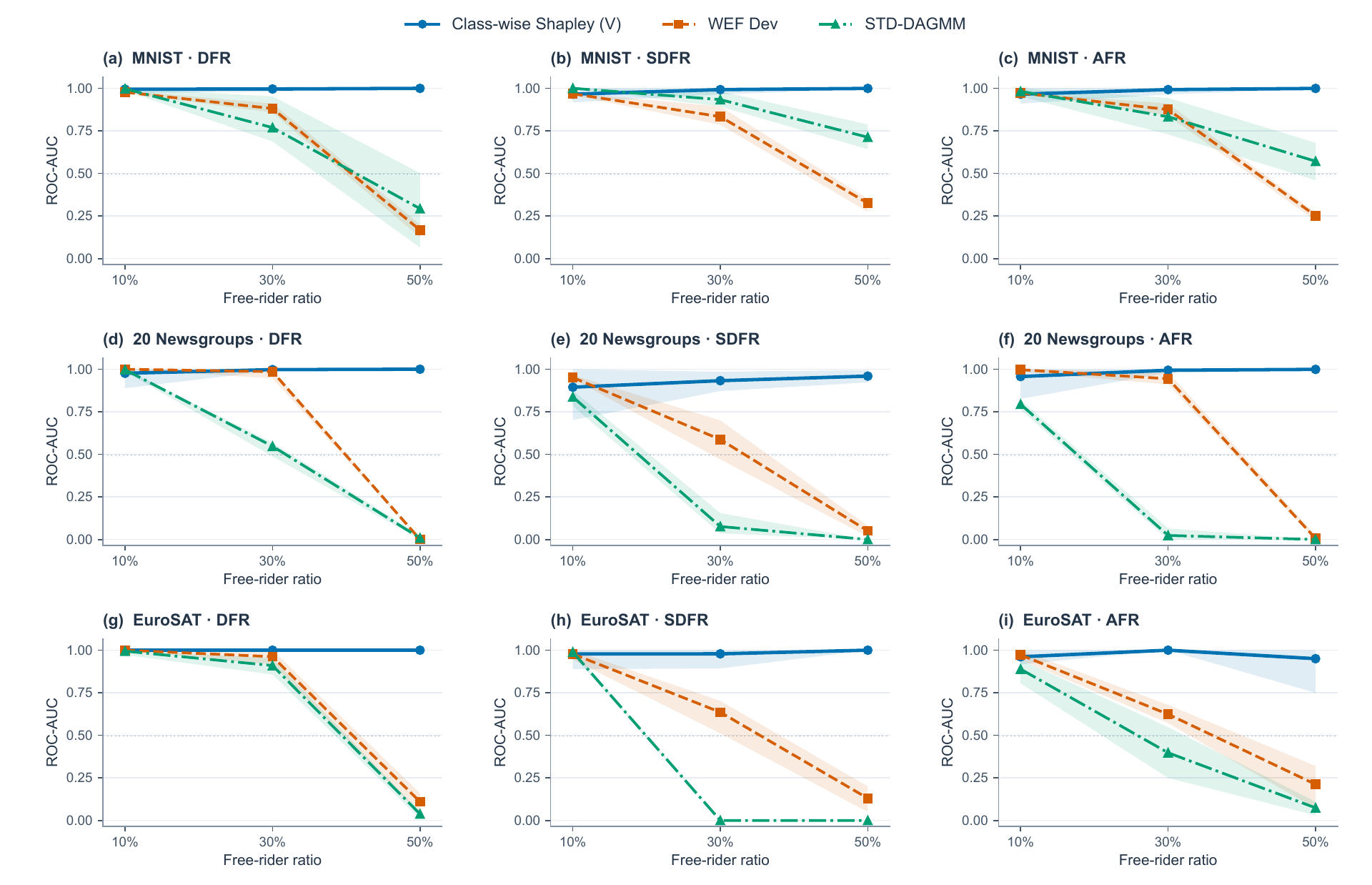}
\caption{ROC-AUC versus free-rider ratio for CSDD, WEF Dev, and STD-DAGMM. Rows show MNIST, 20 Newsgroups, and EuroSAT; columns show DFR, SDFR, and AFR. Each point first averages the four data partitions within a repeat and then averages the repeats. Shaded bands span the range of repeat-level partition means.}
\label{fig:csdd_exp_f04}
\end{figure*}

Fig.~\ref{fig:csdd_exp_f04} shows how this difference changes with the free-rider ratio. At 10\%, the baselines attain high AUC in several settings. As the ratio increases, their curves fall substantially in many panels, whereas CSDD remains high across all three attack types. On MNIST at the 50\% ratio, CSDD obtains 0.999--0.9995 across DFR, SDFR, and AFR; WEF Dev ranges from 0.168 to 0.325, and STD-DAGMM from 0.293 to 0.713. Thus, even under the three conventional attack settings, the gap between CSDD and the baselines becomes pronounced on MNIST as more clients free-ride.

The contrast is stronger on the other two datasets at the 50\% ratio. On 20 Newsgroups, CSDD remains between 0.960 and 1.000 across the three attacks, while WEF Dev is at most 0.051 and STD-DAGMM at most 0.009. On EuroSAT, CSDD remains between 0.950 and 1.000, compared with maxima of 0.212 for WEF Dev and 0.074 for STD-DAGMM. Across all 27 points plotted for CSDD, its lowest AUC is 0.894, occurring for SDFR on 20 Newsgroups at the 10\% ratio. The figure therefore shows that the high macro-AUCs in Table~\ref{tab:csdd_exp_t03} are accompanied by sustained ranking performance as the free-rider ratio changes.

The two sets of experiments provide complementary evidence. The earlier TFFR experiment shows that WEF's weight-evolution evidence can be penetrated even on MNIST. Under the shared DFR, SDFR, and AFR comparisons here, CSDD achieves the highest macro-AUC on every dataset and preserves strong discrimination where both representative baselines lose ranking ability. By evaluating the submitted update's contribution across classes, CSDD provides a more effective detection signal than the tested weight-evolution heuristic and learned update-energy detector.

\subsection{Ablation Studies and Monte Carlo Budget Sensitivity}
\label{subsec:csdd_exp_ablations}

Table~\ref{tab:csdd_exp_t04} examines three choices in the CSDD score: the contribution statistic, temporal aggregation, and variance normalization. The positive-contribution sum already provides substantial discrimination, while the mean of class-wise variances achieves a higher overall AUC. Aggregating contributions over the participation history also produces higher overall AUC than using only recent participations. After variance normalization, the overall AUC remains close to that of the original score.

\begin{table*}[!t]
\centering
\caption{MNIST ablations of contribution statistics and temporal aggregation.}
\label{tab:csdd_exp_t04}
\begingroup\footnotesize
\setlength{\tabcolsep}{3pt}
\renewcommand{\arraystretch}{1.12}
\begin{tabular}{@{}lccccc@{}}
\toprule
Variant & IID & $\alpha=1.0$ & $\alpha=0.5$ & $\alpha=0.1$ & Overall \\
\midrule
\multicolumn{6}{l}{\textit{(a) Contribution statistic: unnormalized}} \\
Positive-contribution sum & $0.9833\pm0.0151$ & $0.9938\pm0.0087$ & $0.9910\pm0.0110$ & $0.8139\pm0.0640$ & $0.9455\pm0.0178$ \\
Mean of variances (CSDD) & $0.9871\pm0.0221$ & $0.9963\pm0.0055$ & $1.0000\pm0.0000$ & $0.9734\pm0.0355$ & $0.9892\pm0.0146$ \\
\midrule
\multicolumn{6}{l}{\textit{(b) Temporal aggregation: unnormalized}} \\
Last participation & $0.9480\pm0.0380$ & $0.9455\pm0.0286$ & $0.9558\pm0.0226$ & $0.8176\pm0.1237$ & $0.9167\pm0.0399$ \\
Last at most 10 participations & $1.0000\pm0.0000$ & $0.9983\pm0.0027$ & $0.9841\pm0.0117$ & $0.8215\pm0.1241$ & $0.9510\pm0.0312$ \\
Mean of variances (CSDD) & $0.9871\pm0.0221$ & $0.9963\pm0.0055$ & $1.0000\pm0.0000$ & $0.9734\pm0.0355$ & $0.9892\pm0.0146$ \\
Variance of mean vector & $0.9760\pm0.0270$ & $1.0000\pm0.0000$ & $1.0000\pm0.0000$ & $1.0000\pm0.0000$ & $0.9940\pm0.0067$ \\
\midrule
\multicolumn{6}{l}{\textit{(c) Normalized variance}} \\
Normalized variance & $0.9989\pm0.0011$ & $0.9983\pm0.0038$ & $0.9900\pm0.0127$ & $0.9612\pm0.0435$ & $0.9871\pm0.0111$ \\
\bottomrule
\end{tabular}
\endgroup
\par\smallskip\begin{minipage}{\linewidth}\footnotesize For each seed, ROC-AUC is averaged over nine attack--ratio conditions per partition (36 in the Overall column); values are the mean $\pm$ sample SD across five seeds. Temporal windows include only actual client participations. The CSDD row is repeated for comparison; only (c) normalizes within-round variance by the mean of squared class contributions plus $10^{-12}$.\end{minipage}
\end{table*}

\paragraph{Contribution statistic.}
The positive-contribution sum obtains an overall AUC of 0.9455, showing that contribution magnitude contains useful ranking information. The mean of within-round class-wise variances used by CSDD reaches 0.9892, an increase of 0.0437. The difference is largest under Dirichlet $\alpha=0.1$, where the AUC rises from 0.8139 to 0.9734. Across all four partitions, the variance-based score exceeds the positive-contribution sum. Thus, class-wise variance is the more discriminative of the two statistics in this experiment.

\paragraph{Temporal aggregation.}
Using only the last participation yields an overall AUC of 0.9167; using the last at most ten participations yields 0.9510. Averaging within-round variances over the full participation history increases the overall AUC to 0.9892. The alternative that first averages the contribution vectors and then calculates their cross-class variance obtains 0.9940, the highest overall AUC in this block. Under $\alpha=0.1$, the two full-history statistics reach 0.9734 and 1.0000, compared with 0.8176 and 0.8215 for the two recent-participation variants. Under IID, CSDD's mean of variances scores 0.9871, while the variance of the mean vector scores 0.9760. The results show higher overall AUC with full-history aggregation, with the relative performance of the two full-history statistics varying by partition.

\paragraph{Variance normalization.}
We normalize each within-round variance by the mean squared class contribution before averaging over actual participations:
\begin{equation}
\widetilde V_{i,t}
=
\frac{V_{i,t}}
{C^{-1}\sum_{c=1}^{C}\widehat\phi_{i,t,c}^{\,2}+10^{-12}}.
\label{eq:csdd_exp_normalized_variance}
\end{equation}
The normalized score achieves an overall AUC of $0.9871\pm0.0111$, close to the unnormalized CSDD result of $0.9892\pm0.0146$. Normalization raises the IID AUC from 0.9871 to 0.9989, while the AUC under $\alpha=0.1$ changes from 0.9734 to 0.9612. Thus, normalization retains a high overall AUC, although its effect differs across partitions.

Together, the three ablations show that both the positive-contribution sum and class-wise variance distinguish free riders, with variance giving the stronger overall result. Full-history aggregation improves the overall AUC relative to the two shorter windows, and variance normalization preserves performance close to the original CSDD score.

\begin{table*}[!t]
\centering
\caption{MNIST sensitivity to the Monte Carlo permutation budget.}
\label{tab:csdd_exp_t05}
\begingroup\small
\setlength{\tabcolsep}{4pt}
\renewcommand{\arraystretch}{1.12}
\begin{tabular}{@{}lccccc@{}}
\toprule
Budget & IID & $\alpha=1.0$ & $\alpha=0.5$ & $\alpha=0.1$ & Overall \\
\midrule
$M=5$ & $0.9830\pm0.0294$ & $0.9969\pm0.0053$ & $1.0000\pm0.0000$ & $0.9680\pm0.0520$ & $0.9870\pm0.0217$ \\
$M=10$ & $0.9885\pm0.0199$ & $0.9969\pm0.0053$ & $1.0000\pm0.0000$ & $0.9797\pm0.0318$ & $0.9913\pm0.0142$ \\
$M=20$ & $0.9960\pm0.0069$ & $0.9938\pm0.0053$ & $1.0000\pm0.0000$ & $0.9918\pm0.0141$ & $0.9954\pm0.0060$ \\
\bottomrule
\end{tabular}
\endgroup
\par\smallskip\begin{minipage}{\linewidth}\footnotesize For each seed, ROC-AUC is averaged over three selected attack--ratio conditions per partition (12 in the Overall column); values are the mean $\pm$ sample SD across three seeds. $M$ denotes the number of permutations sampled per round and class.\end{minipage}
\end{table*}

\paragraph{Monte Carlo permutation budget.}
Table~\ref{tab:csdd_exp_t05} compares $M=5$, $10$, and $20$ permutations for Shapley estimation. Their overall AUCs are $0.9870\pm0.0217$, $0.9913\pm0.0142$, and $0.9954\pm0.0060$, respectively. Under $\alpha=0.1$, AUC rises from 0.9680 to 0.9797 and 0.9918 as $M$ increases; under $\alpha=0.5$, all three budgets achieve 1.0000. The $\alpha=1.0$ AUC is 0.9969 at $M=5$ and $M=10$, and 0.9938 at $M=20$. The smallest tested budget already yields a high overall AUC. Increasing $M$ improves the overall mean and reduces its between-seed standard deviation, with $M=20$ giving the best overall result among the tested budgets.

\subsection{Transfer of Fixed Defense Parameters and Decision Rules}
\label{subsec:csdd_exp_rule_transfer}

Many free-rider detectors use preset thresholds or other fixed decision parameters to turn measured statistics into client classifications. These settings are often chosen empirically and evaluated on the benchmark datasets used in the original study. Even testing across multiple datasets does not ensure that one setting will remain effective when the task, data partition, attack, or free-rider proportion changes. To examine this transfer problem, we evaluate SVRFL with $h=200$ and WEF with $\epsilon=0.05$ on 20 Newsgroups and EuroSAT, without retuning either parameter~\cite{jin2026svrfl,chen2024wef}. In WEF, $\epsilon$ fixes the margin in the boundary $\xi=\max(\mathrm{Dev})-\epsilon$; the numerical boundary itself is recomputed from the observed Dev scores.

On 20 Newsgroups, under the label-group partition with $p=0.5$, a 30\% free-rider ratio, and 50\% client participation, SVRFL permanently removes all free riders under DFR and SDFR, but none under AFR: the respective removal fractions are 1.00, 1.00, and 0.00. On EuroSAT under SDFR and full participation, the reported removal fraction changes from 1.00 with IID data to 0.00 with a Dirichlet partition at $\alpha=0.5$. Across all 12 recorded EuroSAT attack conditions, the reported fraction is 1.00 in six, 0.17 in three, and 0.00 in three. Thus, retaining $h=200$ does not yield consistent removal outcomes across the tested attacks and data partitions.

WEF likewise shows sensitivity to the experimental setting with $\epsilon$ fixed at 0.05. On 20 Newsgroups under SPA and IID data, increasing the free-rider ratio from 10\% to 90\% changes recall from 1.000 to 0.111 and the false-positive rate (FPR) from 0.222 to 1.000. On EuroSAT, all six combinations of RWA, SPA, and DWA with IID or Dirichlet $\alpha=0.5$ produce recall 1.000 and FPR 0.000 at the 10\% ratio, but recall 0.000 and FPR 1.000 at the 90\% ratio. Thus, applying the same WEF decision setting yields substantially different outcomes as the client mixture changes.

These transfer results motivate our use of client-level ROC-AUC as the primary comparison metric. ROC-AUC summarizes how well a detector ranks free riders above benign clients across possible decision thresholds, without requiring a cutoff calibrated in one environment to be reused in another. We use it to compare CSDD and the baseline detectors across datasets, data partitions, attack types, and free-rider ratios. Complete decision-rule transfer records are reported in Supplementary Table~S4.

\section{Limitations}
\label{sec:csdd_limitations}

\paragraph{Dependence on reference data.}
CSDD requires the server to maintain a small labeled reference set that covers the task's classes. Its usefulness depends not only on the total number of examples, but also on class coverage and within-class representativeness. A missing class prevents evaluation of the corresponding utility under the current formulation, while sparse or unrepresentative examples can make class-wise loss estimates unreliable. These errors may propagate to Shapley estimates and their cross-class dispersion, thereby affecting client discrimination. Although averaging the loss within each class avoids directly weighting classes by their reference-set sizes, it does not remove uncertainty caused by inadequate coverage. The current experiments use fixed reference-set configurations and do not systematically quantify this sensitivity. Evaluating the effects of reference-set size, class coverage, and distribution mismatch, together with selection strategies under a limited labeling budget, is therefore an important direction for further study.

\paragraph{Computational overhead.}
CSDD introduces additional computation at the server because it repeatedly constructs coalition models and runs inference on reference data. Monte Carlo sampling and caching of coalition utilities reduce this cost relative to exhaustive Shapley evaluation, but the workload still grows with the permutation budget, the number of participating clients, and the class-specific evaluations required. Actual latency further depends on model size and reference-set size. This overhead may constrain applications with larger client populations per round or tight time budgets for communication rounds, even though the procedure requires no additional local training. The budget sensitivity results show that modest permutation budgets can retain strong discrimination in the tested settings; they do not establish low runtime overhead or scalability to larger systems. Future work should quantify the trade-off between computation and discrimination and investigate adaptive evaluation budgets and more efficient coalition evaluation.

\section{Conclusion}
\label{sec:csdd_conclusion}

This paper presented CSDD, a free-rider detection method based on class-wise Shapley contribution dispersion for federated classification. The TFFR analysis highlighted the distinction between performing local training and submitting the resulting update, motivating evaluation of the contribution conveyed by actual uploads. CSDD treats clients as players in a coalition game and classes as evaluation dimensions, estimates each client's signed contribution to class-specific predictive utility, and summarizes its cross-class dispersion over observed participation rounds.

By evaluating the task effects of received updates, CSDD addresses the reliance of some mathematical heuristics on update statistics or reported training traces. Its cross-class representation also preserves contribution structure that an overall utility score may obscure. Furthermore, CSDD requires no auxiliary neural detector trained on client observations, avoiding dependence on a detector-fitting process that may be influenced by forged observations.

Experiments on MNIST, 20 Newsgroups, and EuroSAT demonstrate strong free-rider discrimination across the tested attack types, data partitions, and attacker proportions. Comparisons with WEF and STD-DAGMM favor CSDD under the evaluated protocols, while ablations support the value of class-wise dispersion and historical aggregation. Together, these findings support class-wise contribution dispersion as an informative signal for free-rider defense in federated classification and provide a basis for further developing contribution-based client assessment.

\input{references}

\end{document}

%% file: references.tex

\setlength{\bibsep}{2pt}